%% file: main.tex
\def\reportfontpath{fonts/optimistic}
\PassOptionsToPackage{capitalize}{cleveref}
\PassOptionsToPackage{sort&compress}{natbib}
\documentclass[10pt,a4paper,numbers]{techreport}
\input{preamble}
\input{report-config}

\begin{document}
  \addtocontents{toc}{\protect\setcounter{tocdepth}{-1}}%
  \enlargethispage{2.0cm}%
  \maketitle
  \vspace{-5pt}
  \reportabstract
  \input{figures/intro_figure}  \clearpage

\input{sections/01_introduction}
\input{sections/02_related_work}
\input{sections/03_benchmark}
\input{sections/04_evaluation}
\input{sections/05_results}
\input{sections/06_analysis}
\input{sections/07_conclusion}

\reportreferences{main}
\end{document}

%% file: preamble.tex
\ifdefined\pdfsuppressptexinfo\pdfsuppressptexinfo=-1\fi
\usepackage{xspace}
\usepackage{graphicx}
\usepackage{tikz}
\usetikzlibrary{arrows.meta,positioning,fit,calc,decorations.pathreplacing}
\usepackage{xurl}
\usepackage{array}
\usepackage{float}
\usepackage{multirow}
\usepackage{ragged2e}
\setlist[itemize]{leftmargin=18pt,noitemsep,topsep=2pt}
\setlist[enumerate]{leftmargin=20pt,noitemsep,topsep=2pt}
\colorlet{tabstripe}{reportSecondary!3!white}
\newcommand{\resulthead}[1]{{\fontsize{7.5}{9}\selectfont\sffamily\bfseries\shortstack{#1}}}
\newcommand{\tablefont}{\fontsize{7}{8.5}\selectfont}


\titlespacing*{\section}{0pt}{10pt plus 2pt minus 2pt}{3pt plus 1pt}
\titlespacing*{\subsection}{0pt}{7pt plus 2pt minus 1pt}{2pt plus 1pt}
\colorlet{missing}{black!35}
\colorlet{grouphead}{reportAccent!10!white}
\newlength{\modelw}
\newcolumntype{Q}{>{\centering\arraybackslash}p{\modelw}}
\DeclareRobustCommand{\mlogo}[2][2.7mm]{\raisebox{-0.15\height}{\includegraphics[height=#1]{assets/logos/#2}}}
\DeclareRobustCommand{\mhead}[3]{\shortstack{\parbox[b][3.6mm][c]{\modelw}{\centering\includegraphics[height=#3]{assets/logos/#1}}\\[1.4pt]{\fontsize{7.5}{9}\selectfont\sffamily\bfseries #2}}}

\newcommand{\boldpara}[1]{\par\vspace{1pt}\noindent\textbf{#1}\enspace}
\newcommand{\boldinline}[1]{\mbox{\textcolor{reportAccent}{\textbf{#1}}}}
\tcbset{trBox/.append style={unbreakable}}
\renewtcolorbox{reporttakeaway}[1][Takeaway]{trBox,title={#1:},attach title to upper={\ },
  top=2mm,bottom=2mm,left=3.5mm,right=3.5mm,before skip=4pt,after skip=4pt}

\definecolor{cvagentcolor}{HTML}{0E7C7B}
\definecolor{cvexpertcolor}{HTML}{6B3FA0}
\DeclareRobustCommand{\agentc}[1]{\textcolor{cvagentcolor}{#1}}
\DeclareRobustCommand{\expertc}[1]{\textcolor{cvexpertcolor}{#1}}
\makeatletter
\newcommand{\settingfont}{\upshape\ttfamily\fontsize{0.92\dimexpr\f@size pt\relax}{\f@baselineskip}\selectfont}
\makeatother
\DeclareRobustCommand{\cvagent}{\agentc{{\settingfont Independent CV Agent}}\xspace}
\DeclareRobustCommand{\cvexpert}{\expertc{{\settingfont CV Expert}}\xspace}

\crefname{section}{Sec.}{Secs.}
\Crefname{section}{Sec.}{Secs.}
\crefname{subsection}{Sec.}{Secs.}
\Crefname{subsection}{Sec.}{Secs.}
\crefname{figure}{Fig.}{Figs.}
\Crefname{figure}{Fig.}{Figs.}
\crefname{table}{Tab.}{Tabs.}
\Crefname{table}{Tab.}{Tabs.}

%% file: report-config.tex
\definecolor{titleGradientStart}{HTML}{F4A02A}
\definecolor{titleGradientEnd}{HTML}{D2386C}
\reportsetup{
  accent=E8731C,resource-layout=stacked,
  title-size=21pt,title-leading=24.5pt,abstract-breakable=false,
  abstract-title-size=11.5pt,abstract-title-leading=13.5pt,
  title-author-gap=7pt,author-affiliation-gap=2.5pt,
  author-size=9.5pt,author-leading=11.5pt,affiliation-resource-gap=4pt,resource-role-gap=4pt
}
\tcbset{trAbstract/.append style={top=2.4mm,bottom=2.4mm,left=5.5mm,right=5.5mm,
  before skip=2pt,after skip=4pt,
  fontupper={\fontsize{9pt}{11.4pt}\selectfont}}}
\makeatletter
\renewcommand\reportabstract{%
  \begingroup
  \iftr@abstractbreakable\tcbset{trAbstract/.append style={breakable}}\fi
  \begin{tcolorbox}[trAbstract,width=\linewidth]
    {\sffamily\bfseries\fontsize{\tr@abstractsize}{\tr@abstractleading}\selectfont Abstract\par}%
    \vspace{0.6ex}\setlength{\parindent}{0pt}\setlength{\parskip}{0pt}%
    \tr@abstract\par
  \end{tcolorbox}
  \endgroup}
\makeatother

\newsavebox{\gradientTextBox}
\newsavebox{\gradientShadedBox}

\DeclareRobustCommand{\project}{%
  \texorpdfstring{\gradientText{\textbf{AutoCV-Bench}}}{AutoCV-Bench}\xspace}
\DeclareRobustCommand{\AutoCVWordmark}{%
  \texorpdfstring{\gradientText{AutoCV-Bench}}{AutoCV-Bench}}
\title{\texorpdfstring{\AutoCVWordmark: Can Frontier Models\\Autonomously Solve Computer Vision Problems?}%
  {AutoCV-Bench: Can Frontier Models Autonomously Solve Computer Vision Problems?}}
\reportauthor[1]{Hanoona~Rasheed}
\reportauthor[1]{Mohammed~Irfan~Kurpath}
\reportauthor[1]{Mohamed~Atef~Abouelhadid}
\reportauthor[1]{Ankan~Deria}
\reportauthor[1]{Diaa~Addeen~Abuhani}
\reportauthor[1]{Mazen~Hany}
\reportauthor[1]{Jaseel~Muhammad}
\reportauthor[1]{Fadillah~Adamsyah~Maani}
\reportauthor[1]{Md~Haider~Zama}
\reportauthor[1]{Bin~Ren}
\reportauthor[2]{Mubarak~Shah}
\reportauthor[3]{Ming-Hsuan~Yang}
\reportauthor[1]{Hisham~Cholakkal}
\reportauthor[1,4]{Fahad~Shahbaz~Khan}
\reportauthor[1,4]{Salman~Khan}

\makeatletter
\renewcommand\tr@authorformat[2]{{\sffamily #2\ifstrempty{#1}{}{\textsuperscript{#1}}}}
\def\tr@affsep{, }
\renewcommand\reportaffiliation[2][]{%
  \ifdefempty{\tr@affiliations}{}{\eappto\tr@affiliations{\tr@affsep}}%
  \def\tr@affsep{, }%
  \gappto\tr@affiliations{{\fontsize{8.5pt}{10.5pt}\selectfont\ifstrempty{#1}{}{\textsuperscript{#1}}#2}}}
\newcommand\reportaffiliationbreak{\gappto\tr@affiliations{\newline}\def\tr@affsep{}}
\renewcommand\tr@resourceformat[3]{{%
  \sffamily\footnotesize
  \makebox[1.2em][c]{\textcolor{reportAccent}{#1}}\hspace{0.4em}%
  \ifstrempty{#3}{#2}{\href{#3}{#2}}\par}}
\renewcommand\tr@resourceseparator{\vspace{1.2pt}}
\makeatother
\reportaffiliation[1]{Mohamed bin Zayed University of Artificial Intelligence}
\reportaffiliationbreak
\reportaffiliation[2]{University of Central Florida}
\reportaffiliation[3]{University~of~California,~Merced}
\reportaffiliation[4]{Apertix}
\reportresource[project]{Project Page:~~\texttt{mbzuai-oryx.github.io/autocv-bench}}{https://mbzuai-oryx.github.io/autocv-bench}
\reportresource[code]{Code and Benchmark:~~\texttt{github.com/mbzuai-oryx/autocv-bench}}{https://github.com/mbzuai-oryx/autocv-bench}
\abstract{Frontier models show strong semantic understanding, yet direct visual inference remains
unreliable on precision-demanding tasks and costly at scale. Instead of using them as predictors, we
study \textbf{autonomous computer vision engineering}, where frontier models build deployable vision
systems. We introduce \project, \textbf{46 application-level computer vision problems} across six
domains, diverse visual inputs, and practical challenges, each with a human expert reference and
compute budget. We evaluate four frontier models as an \cvagent handling end-to-end development and
as a \cvexpert guiding a fixed coding agent. Across the benchmark, frontier models surpass the
coding-agent baseline and reach human references on average, yet rankings depend on the setting:
Claude Fable 5.2 leads \cvagent, whereas Gemini 4 Neon performs best in \cvexpert, with delegation
lifting scores from 68.9 to 69.5 at 59\% lower token cost. Although 75\% of lower-performing runs
select a suitable specialist family, quality hinges on problem formulation, visual representations,
spatial decomposition, and adaptation, leaving hidden shifts, noisy labels, and trained multi-model
pipelines hard. Models also use direct vision to inspect data, masks, and error overlays to refine
pipelines, showing a new role: \emph{not replacing dedicated vision models, but autonomously building
better ones.}}
\AtBeginDocument{\hypersetup{%
  citecolor=reportDeepAccent,linkcolor=reportDeepAccent,urlcolor=reportDeepAccent,
  pdftitle={AutoCV-Bench: Can Frontier Models Autonomously Solve Computer Vision Problems?}}}

\makeatletter

\newcommand{\reportappendix}{%
  \appendix
  \addtocontents{toc}{\protect\setcounter{tocdepth}{2}}%
  \section*{Appendix}%
  \begingroup
  \hypersetup{linkcolor=reportDeepAccent}%
  \fontsize{10}{14}\selectfont
  \renewcommand{\l@subsection}{\@dottedtocline{2}{1.5em}{2.9em}}%
  \@starttoc{toc}%
  \endgroup
  \vspace{12pt}
}
\newcommand{\reportreferences}[1]{%
  \clearpage
  \begingroup
  \small
  \bibliographystyle{plainnat-short}%
  \bibliography{#1}%
  \endgroup
}
\makeatother

\AddToHookNext{shipout/foreground}{%
  \begin{tikzpicture}[remember picture,overlay]
    \node[anchor=south west,inner sep=0pt] at
      ([xshift=2.5cm,yshift=-2.42cm]current page.north west)
      {\includegraphics[height=1.1cm]{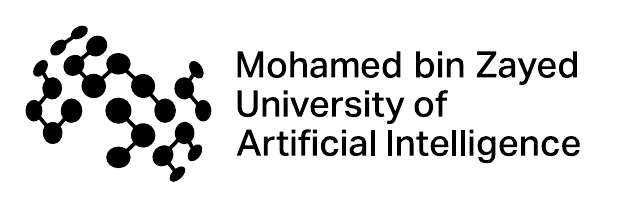}};
  \end{tikzpicture}%
}

%% file: figures/intro_figure.tex
\vspace{1pt}
{\centering\begin{minipage}{\linewidth}\centering
  \captionsetup{font=footnotesize,skip=4pt}
  \includegraphics[width=\linewidth]{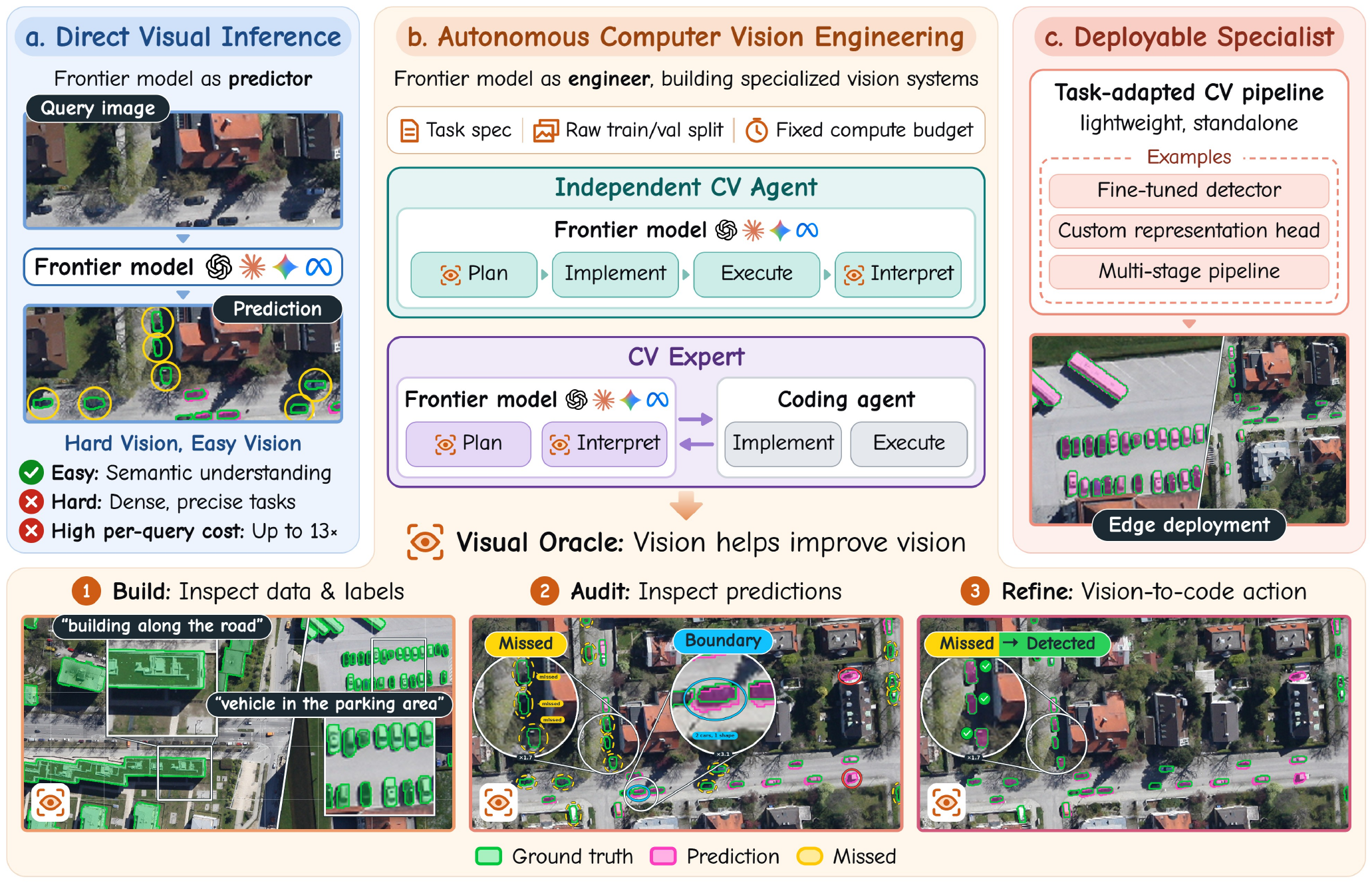}
  \captionof{figure}{\textbf{From direct visual inference to autonomous computer vision engineering.}
  \textbf{(a)}~Direct inference is costly and struggles on dense, precise tasks.
  \textbf{(b)}~In \project, models build vision systems under a fixed budget (\cvagent or \cvexpert), using direct vision as an oracle to build, audit, and refine pipelines.
  \textbf{(c)}~Standalone pipelines deploy at the edge.}
  \label{fig:teaser}
\end{minipage}\par}

%% file: sections/01_introduction.tex
\section{Introduction}
\label{sec:intro}

\textbf{Can a frontier model build a vision system that outperforms the model itself?}
Consider counting hundreds of cells in a microscopy image. A multimodal model may struggle to give an accurate count, yet readily spot where a detector merges touching cells. 
It could use that observation to reformulate counting as density estimation, train a network to predict a density map, and test whether integrating the map yields more accurate counts. 
This example illustrates a distinction central to our study. \emph{The visual reasoning skills required to diagnose and improve a system may differ from those required to perform the task directly.}

In \emph{Hard Vision, Easy Vision}~\citep{rasheed2026hard}, we found that frontier models exhibit strong semantic understanding but still struggle with metric precision, dense prediction, and specialized imagery. 
Running these models on new visual content can also be prohibitively expensive at scale. 
Yet frontier models can draw on decades of computer vision research, write code exceptionally well, and reason about experimental outcomes. 
This work explores: \textit{how effectively can they use these capabilities to build specialized vision systems?}

We study a shift from \textbf{direct visual inference} to \textbf{autonomous computer vision engineering} (\cref{fig:teaser}). 
In the former, a frontier model answers individual queries, sometimes by invoking tools or manipulating images or videos~\citep{gupta2023visual,suris2023vipergpt,openai2025thinking,zheng2026deepeyes}. 
In the latter, the model receives a task specification, data, and a fixed compute budget. 
It designs, trains, and refines a reusable pipeline that can run independently at inference time. 
This allows the cost of development to be amortized across future predictions.

Existing multimodal benchmarks primarily evaluate predictions~\citep{fu2024blink,tong2024eyes,tong2024cambrian}. 
Benchmarks for autonomous machine learning, including MLE-bench~\citep{chan2025mle}, evaluate end-to-end experimentation~\citep{huang2023mlagentbench,wijk2024re,nathani2025mlgym}.
However, an end-to-end score alone reveals little about the decisions that determine success in computer vision. 
An agent may select an appropriate detector yet resize images until the small targets disappear. 
Even a sound approach can fail if the agent spends all its allocated budget debugging the training code.
Given the new paradigm explained in \cref{fig:teaser}, we explore how much of an agent's performance reflects its computer vision expertise, and how much depends on its ability to implement its ideas?

To this end, we introduce \project, a benchmark of \textbf{46 application-level computer vision problems} spanning eight task categories and practical challenges including limited supervision, noisy labels, long-tailed distributions, and domain shift. 
The problems in the benchmark range from adapting a specialist model to developing custom models and composing multiple components in a complex computer vision application pipeline. 
Each problem includes a human expert reference solution, a task-specific evaluation protocol, and a fixed GPU and time budget reflecting real-world constraints.

We evaluate four frontier models in two complementary settings. As an \cvagent, each model plans experiments, writes code, trains models, and debugs and refines its solution. 
As a \cvexpert, it makes methodological decisions and interprets experimental results while a common coding agent implements and executes its plans. 
Holding the implementer fixed lets us study whether the strongest end-to-end agent also makes the best methodological decisions.

Our study reveals three key findings.
\begin{itemize}
    \item \textbf{Knowing what to use is easier than knowing how to use it.} Even among lower-performing runs, 75\% select an appropriate specialist model family. Solution quality depends critically on problem formulation, representation granularity, spatial decomposition, and adaptation strategies. Although 85\% of problems involve distribution shift, only $\sim$13\% of runs employ explicit domain or test-time adaptation.

    \item \textbf{Separating scientific reasoning from implementation changes model rankings.} Claude Fable 5.2 leads as an \cvagent, while Gemini 4 Neon emerges as the strongest \cvexpert. Across models, delegation of implementation improves the average benchmark score from 68.9 to 69.5 while reducing development token costs by 59\%.

    \item \textbf{Vision helps improve vision.} Frontier models use their own perceptual capabilities to inspect data, audit predictions, identify annotation inconsistencies, and translate visual observations into concrete pipeline improvements. This reveals a complementary role for multimodal intelligence beyond direct prediction.
\end{itemize}

Our findings suggest that direct inference benchmarks capture only part of the potential of frontier models in computer vision. AutoCV-Bench opens a broader direction for evaluating their ability to formulate, develop, and improve specialized vision systems autonomously.

%% file: sections/02_related_work.tex
\section{Related Work}
\label{sec:related}

Prior multimodal benchmarks compare general-purpose vision-language models against specialist models on targeted
perception and reasoning tasks~\citep{fu2024blink,tong2024eyes,tong2024cambrian,maaz2024video,rasheed2026videomathqa}.
Our prior study~\citep{rasheed2026hard} systematically analyzes which computer vision tasks recent frontier models can
and cannot solve directly, identifying strong semantic understanding yet persistent gaps in metric precision, dense
prediction, specialist imagery, and deployment efficiency. 
Agentic vision models address part of this gap through visual programming that chains frozen tools per
query~\citep{gupta2023visual,suris2023vipergpt}, or through ``thinking with images'' methods that interactively crop,
zoom, or manipulate images and
videos~\citep{hu2024visual,openai2025thinking,zheng2026deepeyes,su2025thinking,rasheed2025video}. At
test time, they cover only training-free composition rather than building and adapting standalone vision pipelines. 
Beyond inference-time reasoning, recent benchmarks evaluate autonomous agents on end-to-end ML experimentation and
scientific discovery under compute budgets or human
references~\citep{huang2023mlagentbench,wijk2024re,nathani2025mlgym,chen2025scienceagentbench,xu2026researchclawbench}.

Most closely related, MLE-bench~\citep{chan2025mle} curates Kaggle competitions that include image-based tasks, but
these largely rely on standard supervised RGB splits without a taxonomy of practical vision bottlenecks. \project fills
this gap with application-level computer vision problems spanning diverse visual modalities and distribution
shift, paired with human expert traces and diagnostics across modeling approaches and practical challenges
(\cref{sec:benchmark}). Existing coding and ML benchmarks primarily evaluate a single autonomous agent that handles both
planning and coding~\citep{jimenez2024swe,wang2025openhands,jiang2025aide}, while recent agent
frameworks separate high-level planning from low-level code editing~\citep{xia2024agentless,erdogan2025plan}. Closest to
our decoupled evaluation, \citet{si2026towards} separate research ideation from GPU execution using a fixed implementer
on LLM training codebases. \project compares end-to-end and decoupled evaluation (\cref{sec:framework}) on heterogeneous,
from-scratch CV problems with a general-purpose coding agent, isolating CV expertise from systems execution
and revealing setting-dependent ranking reversals at lower cost (\cref{sec:delegation,sec:trajectories}). Finally, whereas SWE-bench
Multimodal~\citep{yang2025swe} examines visual inspection of front-end UI bugs, our analysis shows frontier models
using direct vision during development as a visual oracle to explore raw data and domain shifts, diagnose predictions,
refine transforms, and analyze annotations (\cref{sec:trajectories}).

%% file: sections/03_benchmark.tex
\section{\project}
\label{sec:benchmark}

\subsection{Benchmark Coverage and Taxonomy}
\label{sec:coverage}

\begin{figure}[t]
  \centering
  \includegraphics[width=\linewidth,trim={0.5bp 3bp 1.5bp 3bp},clip]{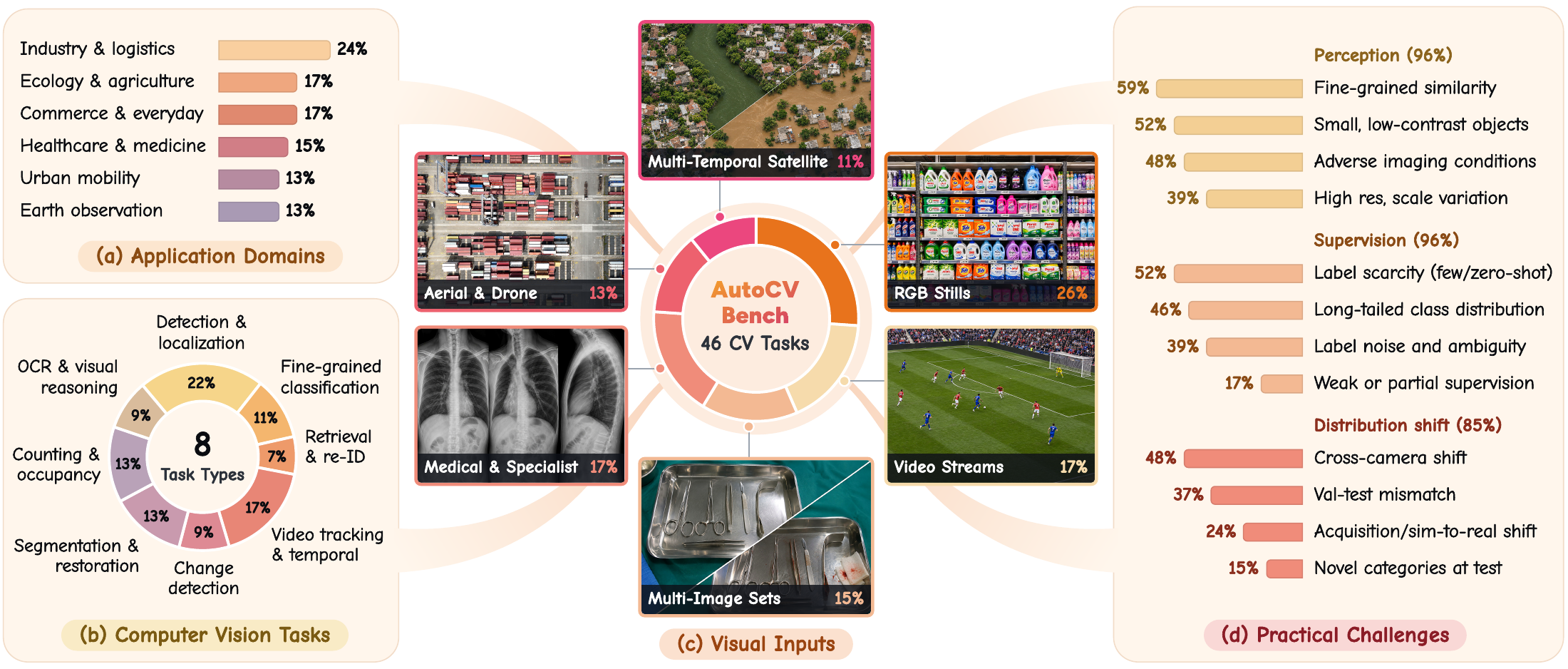}%
  \caption{\textbf{Overview of \project coverage.} Distribution of the 46 problems across four dimensions:
  (a)~application domains, (b)~primary CV tasks, (c)~visual input types, and (d)~practical challenges grouped into
  perception, supervision, and distribution shift. All percentages are computed over the 46 problems.}
  \label{fig:coverage}
\end{figure}

\project comprises \textbf{46 application-level computer vision problems} spanning six application domains and drawn
from 77 publicly available datasets. Across the benchmark, 19 problems combine two or more source datasets, 40 provide
labeled training data, and 6 evaluate zero-shot generalization. We characterize each problem along \textbf{four
dimensions}: CV tasks, domains, visual inputs, and practical challenges (\cref{fig:coverage}).

\boldinline{CV Tasks:} We group the problems into eight primary CV task categories: (i)~fine-grained classification,
(ii)~retrieval and re-identification, (iii)~OCR and visual reasoning, (iv)~object detection and localization,
(v)~counting and occupancy estimation, (vi)~dense segmentation and restoration, (vii)~change detection and comparison,
and (viii)~video tracking and temporal understanding. Because practical applications often combine multiple capabilities,
we also annotate all underlying CV tasks for each problem. Overall, \textbf{72\% of the problems span two or more task categories}
(mean 2.1). E.g., fine-grained classification is primary in 11\% of problems but required as a sub-capability in 59\%.
\boldinline{Application Domains:} The benchmark covers \textbf{six application domains}: industry and logistics (24\%),
ecology and agriculture (17\%), commerce and everyday applications (17\%), healthcare and medicine (15\%), Earth
observation (13\%), and urban mobility (13\%). Each domain accounts for 13--24\% of the benchmark, maintaining
balanced coverage across application areas.
\boldinline{Visual Inputs:} Visual inputs \textbf{extend beyond standard RGB still images in 74\% of the problems},
leaving conventional RGB stills at 26\%. The remaining problems span video streams (17\%), multi-image, paired, or
reference-guided sets (15\%), medical and specialist sensors including X-ray, microscopy, gigapixel whole-slide,
dermoscopy, camera-trap, and underwater frames (17\%), aerial and drone imagery (13\%), and multi-temporal satellite
imagery (11\%).
\boldinline{Practical Challenges:} We group practical challenges into three categories: (i)~\emph{perception} (96\%),
covering fine-grained similarity, small or low-contrast targets, occlusion, dense scenes, scale variation, and adverse
imaging; (ii)~\emph{supervision} (96\%), covering label scarcity, long-tailed distributions, noisy or partial
annotations, open-set rejection, and training-free rules; and (iii)~\emph{distribution shift} (85\%), covering unseen
sites, cameras, sensors, seasons, subjects, and target categories~\citep{koh2021wilds}, with 30\% combining multiple shifts. Notably,
\textbf{78\% of problems span all three challenges}, requiring solutions that jointly address
perceptual difficulty, supervision limits, and out-of-distribution generalization.
All 46 problems are built from publicly available datasets~\citep{ditria2020automating,gao2021towards,adam2025wildlifereid,hughes2015open,singh2020plantdoc,usuyama2020epillid,yaniv2016national,nlm2021pillbox,hecklerkram2026mvtec,huang2019pcb,mery2015gdxray,ferguson2018detection,gupta2019creating,toker2022dynamicearthnet,vincent2024satellite,kasmi2023crowdsourced,saintefaregarnot2021panoptic,vanetten2018spacenet,gfdrr2020opencities,pacheco2020pad,tschandl2018ham10000,irvin2019chexpert,saporta2022benchmarking,hung2017applying,ljosa2012annotated,ehteshamibejnordi2017diagnostic,litjens2018camelyon,goldman2019precise,varol2015toward,nath2020deep,bashkirova2022zerowaste,twinanda2017endonet,nwoye2022rendezvous,beery2020iwildcam,koh2021wilds,wen2020ua,milan2016mot16,somers2024soccernet,cui2023sportsmot,deliege2021soccernet,sridhar2020include,mahmoud2014khatt,marti2002iam,grosicki2011icdar,atreya2025roboarena,lu2025robofac,sahoo2025iwatchroad,ihsan2024pothole,arya2024rdd2022,chitholian2020annotated,du2018unmanned,zhu2022detection,dealmeida2015pklot,aggarwal2019fashion,han2017automatic,liu2016deepfashion,gulsoylu2025trudi,smakk2023tray,beery2018recognition,pepechuycg2026iqgitc,nah2017deep,rim2020real,schwenk2022aokvqa,marino2019ok,goyal2017making,hsieh2017drone,hursttarrab2020robust,mayershofer2020loco,capstone2023warehousepallets,advait2025warehousepallets,warehousecvotz2024warehouse,saraht2026pallet,bdanko2026overheadrgb,bdanko2026overheadperson,duan2020rapid,li2019supervised,tezcan2022wepdtof,marichal2026deepcs,marichal2025urudendro,quinton2021crop,mitash2023armbench,lewis2021idid,vieiraesilva2023insplad,tao2020detection,vieiraesilva2021stn,xiang2018posecnn,brachmann2014learning,hodan2018bop}.

\subsection{Taxonomy of Modeling Approaches}
\label{sec:modeling}

Different CV problems call for different modeling approaches, and choosing a suitable method requires understanding the
underlying challenge, objective, and supervision. To examine whether frontier models select appropriate methods and how
performance varies across them (\cref{tab:results,sec:approaches}), we organize problems into \textbf{five modeling approaches
across three families}: \emph{single-model adaptation} (33\%), \emph{custom model or representation design}
(26\%), and \emph{multi-model pipelines} (41\%).

\textbf{Single-model adaptation (SMA)} requires selecting and adapting a pretrained model under task data and compute
constraints, matching model choice to required visual cues (e.g., fine spatial detail for localization or distinctive
local patterns for matching). Adaptation involves assessing how well the learned representation transfers to the target
domain, deciding whether task-specific training is needed, and calibrating predictions with available supervision.
Because model selection and calibration depend on how well validation reflects deployment, we split SMA into two
approaches: \textbf{faithful validation (\mbox{SMA-Std})}, where validation performance transfers to the test set, and
\textbf{hidden distribution shift (\mbox{SMA-Shift})}, where validation does not capture a test-time distribution shift.

\textbf{Custom model or representation design (CMD)} applies when a standard formulation omits relationships the model
must capture or distinctions the output must preserve. Solving these problems requires choosing (i)~how to represent
inputs so that the model can relate observations across space, time, or views, (ii)~whether to predict targets directly
or via structure-preserving intermediate targets, (iii)~a suited architecture and training objective, and (iv)~a decoding
strategy recovering the required output.

\textbf{Multi-model pipelines (MMP)} address problems whose final prediction depends on linked subtasks, requiring
agents to decompose the problem, select a suitable model for each subtask, and integrate these models into an
end-to-end pipeline. Because errors propagate across stages, agents must inspect intermediate outputs to identify where
a failure originates and evaluate its metric impact. We distinguish \textbf{training-free pipelines (MMP-Free)}, composing
frozen specialists, from \textbf{trained pipelines (MMP-Train)}, which require task-specific training of one or more
stages where upstream updates alter downstream inputs.

\subsection{Benchmark Design and Construction}
\label{sec:design}

In constructing \project, we prioritize problems requiring substantial exploration and task-specific adaptation over
off-the-shelf fine-tuning. We select the 46 problems from \textbf{85 real-world applications} across four stages:
(i)~application identification and formulation, (ii)~preliminary experimentation and refinement, (iii)~human reference
development, and (iv)~independent review and verification.

Each candidate application combines one or more vision capabilities (e.g., post-disaster damage assessment~\citep{gupta2019creating} requires
localizing buildings across pre- and post-disaster satellite imagery, identifying structural changes, and estimating
damage severity for unseen disasters). For each candidate, we select datasets and define input--output specifications,
supervision, and evaluation criteria. Preliminary coding-agent experiments then flag problems readily solved by standard
approaches, which are excluded or reformulated with harder supervision, distribution, or compute constraints.

Following recent agent evaluations~\citep{wijk2024re}, a team of ten researchers pursuing master's or PhD degrees in AI and CV develops reference solutions for
the remaining candidate problems. For each problem, the author investigates existing methods and pretrained models,
explores alternative strategies, and iteratively refines the solution from experimental observations over one to three
days using online resources, public implementations, and coding assistants. Each author maintains an experimental trace
of approaches, intermediate results, failure modes, methodological decisions, and GPU time. Three reviewers inspect
each candidate and trace to assess the methodological exploration and task-specific adaptation required, excluding or
returning problems needing limited experimentation. We further refine task specifications,
evaluation metrics, data splits, and reference solutions, yielding the final 46 benchmark problems.

%% file: sections/04_evaluation.tex
\section{Evaluation Framework}
\label{sec:framework}

\boldpara{Evaluation settings.} To examine whether frontier models possess genuine computer vision knowledge and can
apply it to practical problems, we evaluate them in \textbf{two complementary settings}, \cvagent and \cvexpert. Comparing the
two settings allows us to study how each model's strengths vary across tasks and roles and how separating reasoning from
execution affects solution quality and development cost. In \cvagent, a single autonomous agent powered solely by the
evaluated model (via OpenHands~\citep{wang2025openhands}, with no auxiliary LLM) handles end-to-end development, from data inspection, diagnosis,
method selection, coding, and training to debugging, refinement, and delivery. In \cvexpert, a planner--implementer loop
decouples reasoning from coding: the evaluated \emph{planner} receives the task specification, initial example images,
and validation reports to direct successive experiments run by a fixed coding-agent \emph{implementer}, isolating CV
reasoning and decisions while holding implementation fixed.

\boldpara{Models and baselines.} We evaluate four frontier models across four families: GPT-6 Astra (Astra), Claude
Fable 5.2 (Fable), Gemini 4 Neon (Neon), and Muse Wonder Full (Muse), using \texttt{high} reasoning effort for the
first three and \texttt{xhigh} for Muse to match effort and cost. In \cvexpert, Claude Code with Claude Sonnet 5.5
(\texttt{high} effort) serves as the fixed implementer, restricted to file operations and Bash (web search, MCP,
memory, and subagents disabled) and instructed to follow planner orders without proposing methods or next steps. A
\emph{coding-agent-only baseline} runs the same implementer alone to isolate planner value, and both settings are
compared against the human expert reference for each task (\cref{sec:design}).

\boldpara{Experimental setup and budgets.} Following prior ML-agent benchmarks~\citep{huang2023mlagentbench,chan2025mle}, runs execute in an isolated sandbox with access only to the task
specification and train/validation data, while test labels remain hidden; agents may use public pretrained models not
trained on the target dataset. Each task is assigned one of three resource budgets matched to its compute demand:
\textbf{R1} (1~GPU, 4~h), \textbf{R2} (2~GPUs, 8~h), or \textbf{R3} (4~GPUs, 8~h), defining concurrent GPUs and
development wall-clock time followed by a 30-minute delivery window before offline test evaluation under the same budget
as the human reference. Development cost totals token usage across all calls (single agent in \cvagent; planner and
implementer in \cvexpert).

\boldpara{Evaluation metrics.} Each problem uses its domain-standard primary metric, spanning 40 metrics across 13
families (e.g., AP, IoU, HOTA, IDF1, FROC, and count error). For cross-task aggregation, we report a unified 0--100
higher-is-better score $s_{100}$, keeping the native 0--100 higher-is-better metrics unchanged and mapping the remaining
onto the same scale.

%% file: sections/05_results.tex
\section{Experimental Results}
\label{sec:results}

\input{tables/results_main}

\subsection{Overall Performance}
\label{sec:overall}

\boldpara{Autonomous CV capability.} Frontier models consistently build effective CV solutions across \project,
outperforming the coding-agent baseline by a wide margin in both settings (\cref{tab:results}). In \cvexpert, a
frontier planner lifts mean score from 50.7 to 66.5--72.8 across models, outperforming the standalone coding agent on
nearly every task. This 16--22 point gap isolates the contribution of CV expertise and methodological planning beyond
general coding ability, consistent with prior findings on scientific coding agents~\citep{chen2025scienceagentbench}. Across both settings, the frontier models also reach performance levels broadly consistent with
the human expert reference (67.4 mean), though substantial headroom remains on hidden distribution shifts and trained
multi-model pipelines (\cref{sec:analysis}).

\boldpara{Model performance across settings.} Comparing the four models between \cvagent and
\cvexpert shows that the best-performing model changes with the evaluation setting. In \cvagent, Fable leads with a mean score of 72.1, followed by Neon (71.2) and Astra
(68.5), while Muse trails at 64.0. Fable achieves the best score on 54\% of the tasks and leads in 6 of the
8 CV task categories. In the \cvexpert setting, however, Neon performs best, reaching a mean score of
72.8 ahead of Fable (70.2), Astra (68.5), and Muse (66.5), attaining the best score on 63\% of the tasks and leading in
all 8 categories. Comparing the two settings therefore reveals each model's relative strengths and weaknesses across
planning and execution, clarifying which setting each model is best suited for. When coding is delegated to a shared
implementer, Neon performs best as a CV planner and Muse improves by 2.5 points, approaching the performance of the
other frontier models.

\begin{reporttakeaway}[Takeaway]
Frontier models outperform the coding-agent-only baseline by 16--22 points and reach human-reference performance across
\project. The leading model depends on the setting: Fable leads \cvagent (72.1), whereas Neon leads \cvexpert (72.8),
reflecting distinct strengths in end-to-end execution versus CV expertise.
\end{reporttakeaway}

\subsection{Impact of Separating Reasoning from Implementation}
\label{sec:delegation}

\begin{table}[t!]
  \centering
  \footnotesize
  \setlength{\tabcolsep}{4.5pt}
  \renewcommand{\arraystretch}{1.15}
  \begin{tabular*}{\linewidth}{@{\extracolsep{\fill}}lrrrrrrrrc@{}}
    \toprule
     & \multicolumn{3}{c}{\sffamily\bfseries Mean Score} & \multicolumn{3}{c}{\sffamily\bfseries Mean Cost / Run (\$)} & \multicolumn{2}{c}{\sffamily\bfseries \expertc{CV Expert}} & \\
    \cmidrule(lr){2-4}\cmidrule(lr){5-7}\cmidrule(lr){8-9}
    \sffamily\bfseries Model & \sffamily\bfseries \agentc{Agent} & \sffamily\bfseries \expertc{Expert} & \sffamily\bfseries $\Delta$ & \sffamily\bfseries \agentc{Agent} & \sffamily\bfseries \expertc{Expert} & \sffamily\bfseries $\Delta$ Cost & \sffamily\bfseries Planner & \sffamily\bfseries Rounds & \sffamily\bfseries Timeout \\
    \midrule
    \makebox[4.2mm][c]{\mlogo[2.6mm]{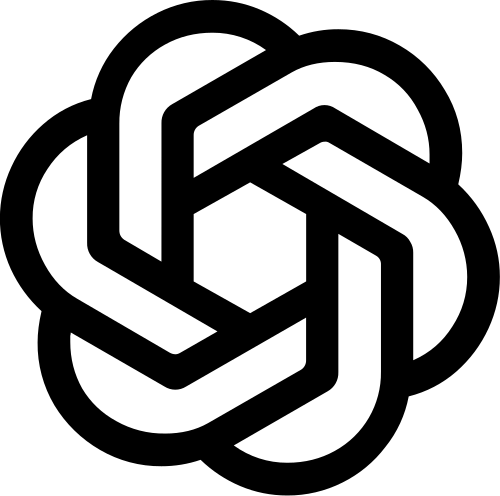}}\,GPT-6 Astra       & 68.5 & 68.5 & 0.0 & 22.61 & 7.65 & $-$66\% & 35\% & 10.0 & 2\% $\to$ 0\% \\
    \makebox[4.2mm][c]{\mlogo[2.65mm]{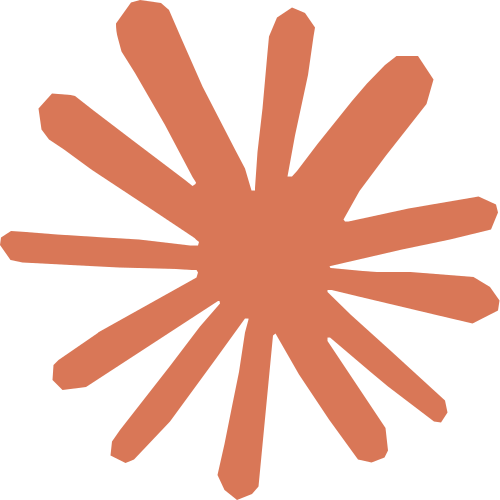}}\,Claude Fable 5.2 & \textbf{72.1} & 70.2 & $-$1.9 & 22.78 & 6.33 & \textbf{$-$72\%} & 61\% & 4.0 & 0\% $\to$ 0\% \\
    \makebox[4.2mm][c]{\mlogo[2.8mm]{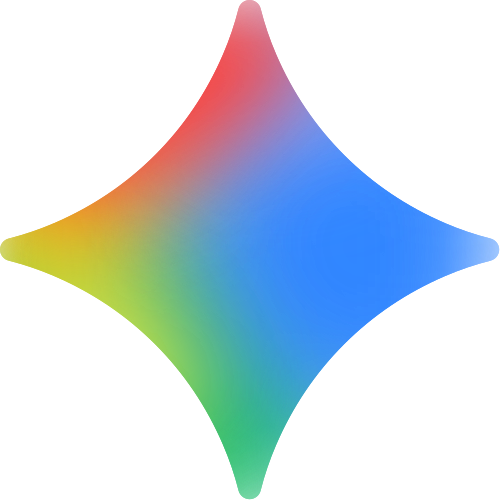}}\,Gemini 4 Neon     & 71.2 & \textbf{72.8} & +1.6 & 11.22 & 8.57 & $-$24\% & 30\% & 8.0 & 48\% $\to$ 11\% \\
    \makebox[4.2mm][c]{\mlogo[1.9mm]{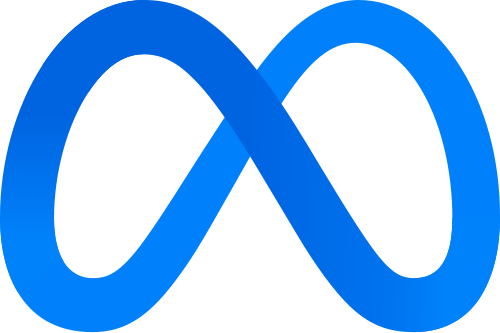}}\,Muse Wonder Full    & 64.0 & 66.5 & \textbf{+2.5} & 8.16 & \textbf{3.81} & $-$53\% & 21\% & 6.0 & 2\% $\to$ 0\% \\
    \midrule
    \rowcolor{tabstripe}
    Average & 68.9 & 69.5 & +0.5 & 16.19 & 6.59 & $-$59\% & 38\% & 7.0 & 13\% $\to$ 3\% \\
    \bottomrule
  \end{tabular*}
  \caption{\textbf{Quality and development cost across evaluation settings.} Mean scores ($s_{100}$) and per-run costs
  for \cvagent (\agentc{Agent}) and \cvexpert (\expertc{Expert}). \emph{Planner} denotes the planner share of \cvexpert
  cost, \emph{Rounds} the median number of work orders, and \emph{Timeout} the share of runs reaching the time limit
  (\agentc{Agent} $\to$ \expertc{Expert}).}
  \label{tab:cost}
\end{table}

\boldpara{Quality and cost efficiency of delegation.} Decoupling computer vision planning from code execution maintains
overall solution quality while substantially reducing cost (\cref{tab:cost}). Moving from
\cvagent to \cvexpert preserves performance across the top three models (70.6 to 70.5) and
raises the four-model average from 68.9 to 69.5, while lowering average per-run cost by 59\% (from \$16.19 to \$6.59).
In \cvexpert, the frontier planner accounts for 38\% of the total cost on average, moving routine coding and
debugging to a cheaper implementer without sacrificing performance.

\boldpara{Model-specific cost--quality trade-offs.} Separating planning from execution affects each model based on its
balance of CV reasoning and coding (\cref{tab:cost}).
(i)~Astra maintains identical accuracy (68.5 in both settings) at 66\% lower cost, making delegation \emph{a pure
efficiency gain}.
(ii)~Fable achieves the largest cost cut (72\%) but drops 1.9 points (72.1 to 70.2): as an independent agent it finishes
all runs on time, whereas as a planner it stops early with roughly half as many rounds (median 4.0 vs.\ 10.0 for Astra
and 8.0 for Neon), making it \emph{better suited to \cvagent}.
(iii)~Neon improves in both quality (+1.6 points, 71.2 to 72.8) and cost ($-$24\%): delegating implementation cuts
timeouts from 48\% to 11\%, enabling further refinement and \emph{the highest \cvexpert score}.
(iv)~Muse benefits most (+2.5 points, 64.0 to 66.5; $-$53\% cost), pairing its planning with a dedicated implementer
for \emph{simultaneous quality and efficiency gains}.

\begin{reporttakeaway}[Takeaway]
Separating planning from implementation maintains overall performance (68.9 to 69.5) at 59\% lower cost: Astra saves
66\% at identical quality, Fable saves 72\% ($-$1.9 from early stopping), and Neon (+1.6, $-$24\%) and Muse (+2.5,
$-$53\%) improve on both quality and cost.
\end{reporttakeaway}

%% file: tables/results_main.tex
\begin{table}[b!]\centering\tablefont\setlength{\tabcolsep}{2.1pt}\setlength{\modelw}{0.78cm}
\begin{tabular*}{\linewidth}{@{\extracolsep{\fill}}llQQ@{\hspace{12pt}}QQQQ@{\hspace{12pt}}QQQQ@{}}
\toprule
\multicolumn{4}{c}{} & \multicolumn{4}{c}{\resulthead{\agentc{Independent CV Agent}}} & \multicolumn{4}{c}{\resulthead{\expertc{CV Expert}}}\\
\cmidrule(lr){5-8}\cmidrule(l){9-12}\addlinespace[3pt]
\resulthead{Task} & \resulthead{Metric} & \resulthead{Human\\expert} & \resulthead{Coding\\agent} & \mhead{openai}{Astra}{3.3mm} & \mhead{claude}{Fable}{3.35mm} & \mhead{gemini}{Neon}{3.5mm} & \mhead{meta}{Muse}{2.3mm} & \mhead{openai}{Astra}{3.3mm} & \mhead{claude}{Fable}{3.35mm} & \mhead{gemini}{Neon}{3.5mm} & \mhead{meta}{Muse}{2.3mm}\\
\midrule
\rowcolor{grouphead}\multicolumn{12}{@{}l@{}}{\sffamily\bfseries\color{reportDeepAccent} Single-Model Adaptation: Faithful Validation (SMA-Std)}\\
Retail shelf product detection & AP & \cellcolor[HTML]{97D7B2}61.6 & \cellcolor[HTML]{A6DEB9}59.6 & \cellcolor[HTML]{94D6B1}61.9 & \cellcolor[HTML]{95D6B1}61.9 & \cellcolor[HTML]{91D5B0}\textbf{62.4} & \cellcolor[HTML]{9DDAB5}60.8 & \cellcolor[HTML]{96D7B2}61.7 & \cellcolor[HTML]{97D8B3}61.6 & \cellcolor[HTML]{92D6B1}\textbf{62.2} & \cellcolor[HTML]{99D8B3}61.4\\
Fashion product retrieval & nDCG & \cellcolor[HTML]{A5DDB8}79.3 & \cellcolor[HTML]{EDF2B0}66.2 & \cellcolor[HTML]{97D8B3}81.6 & \cellcolor[HTML]{91D5B0}\textbf{82.7} & \cellcolor[HTML]{94D6B1}82.1 & \cellcolor[HTML]{C9EAB9}73.1 & \cellcolor[HTML]{ACE0BB}78.0 & \cellcolor[HTML]{A6DDB8}79.1 & \cellcolor[HTML]{99D8B3}\textbf{81.3} & \cellcolor[HTML]{9DDAB5}80.6\\
Queue length estimation & Acc. & \cellcolor[HTML]{BEE7BB}87.0 & \cellcolor[HTML]{F5B7B0}10.4 & \cellcolor[HTML]{A8DEB9}91.5 & \cellcolor[HTML]{98D8B3}94.6 & \cellcolor[HTML]{91D5B0}\textbf{96.1} & \cellcolor[HTML]{BAE5BC}87.9 & \cellcolor[HTML]{ACE0BB}90.6 & \cellcolor[HTML]{C4E9BA}85.8 & \cellcolor[HTML]{A3DDB8}92.4 & \cellcolor[HTML]{97D8B3}\textbf{94.8}\\
Drone-view object detection & AP & \cellcolor[HTML]{D4EEB7}32.7 & \cellcolor[HTML]{F5E7AC}28.9 & \cellcolor[HTML]{BFE7BB}34.4 & \cellcolor[HTML]{A5DDB8}36.5 & \cellcolor[HTML]{9FDBB6}\textbf{36.9} & \cellcolor[HTML]{DCEFB5}32.0 & \cellcolor[HTML]{BFE7BB}34.4 & \cellcolor[HTML]{A4DDB8}36.5 & \cellcolor[HTML]{91D5B0}\textbf{38.0} & \cellcolor[HTML]{C5E9BA}33.9\\
Lymph-node metastasis detection & FROC & \cellcolor[HTML]{C8EAB9}76.2 & \cellcolor[HTML]{F5B7B0}28.5 & \cellcolor[HTML]{A7DEB9}82.2 & \cellcolor[HTML]{91D5B0}\textbf{86.1} & \cellcolor[HTML]{ADE1BC}81.0 & \cellcolor[HTML]{F7C0AE}54.1 & \cellcolor[HTML]{AADFBA}81.7 & \cellcolor[HTML]{ADE1BC}81.0 & \cellcolor[HTML]{9AD9B4}\textbf{84.4} & \cellcolor[HTML]{BFE7BB}77.9\\
Small-animal species recognition & Macro-F1 & \cellcolor[HTML]{F7E4AB}58.8 & \cellcolor[HTML]{F5B7B0}41.5 & \cellcolor[HTML]{D0EDB8}68.3 & \cellcolor[HTML]{A1DBB6}\textbf{76.0} & \cellcolor[HTML]{D9EEB6}66.7 & \cellcolor[HTML]{C9EAB9}69.4 & \cellcolor[HTML]{D1EDB8}68.2 & \cellcolor[HTML]{91D5B0}\textbf{78.6} & \cellcolor[HTML]{BFE7BB}71.1 & \cellcolor[HTML]{ECF2B0}63.0\\
Handwritten text recognition & CER $\downarrow$ & \cellcolor[HTML]{F9E1A9}2.17 & \cellcolor[HTML]{F5B7B0}5.30 & \cellcolor[HTML]{D8EEB6}1.88 & \cellcolor[HTML]{91D5B0}\textbf{1.60} & \cellcolor[HTML]{A0DBB6}1.65 & \cellcolor[HTML]{E8F1B1}1.97 & \cellcolor[HTML]{F9D4AA}2.30 & \cellcolor[HTML]{D4EDB7}1.86 & \cellcolor[HTML]{B5E3BC}\textbf{1.73} & \cellcolor[HTML]{F2ECAE}2.06\\
\midrule
\rowcolor{grouphead}\multicolumn{12}{@{}l@{}}{\sffamily\bfseries\color{reportDeepAccent} Single-Model Adaptation: Hidden Distribution Shift (SMA-Shift)}\\
Motion deblurring & PSNR & \cellcolor[HTML]{D7EEB6}31.8 & \cellcolor[HTML]{E6F1B2}30.5 & \cellcolor[HTML]{F2EAAD}28.8 & \cellcolor[HTML]{D0EDB8}\textbf{32.4} & \cellcolor[HTML]{DCEFB5}31.3 & \cellcolor[HTML]{E1F0B3}30.9 & \cellcolor[HTML]{D9EEB6}31.6 & \cellcolor[HTML]{D2EDB8}\textbf{32.2} & \cellcolor[HTML]{D6EEB7}31.9 & \cellcolor[HTML]{DFEFB4}31.1\\
Robot placement success & Acc. & \cellcolor[HTML]{D2EDB8}80.3 & \cellcolor[HTML]{F9E2AA}68.8 & \cellcolor[HTML]{DFEFB4}77.6 & \cellcolor[HTML]{E2F0B3}76.8 & \cellcolor[HTML]{D3EDB7}\textbf{80.1} & \cellcolor[HTML]{DBEFB5}78.5 & \cellcolor[HTML]{EEF0AF}73.9 & \cellcolor[HTML]{DCEFB5}78.2 & \cellcolor[HTML]{D0EDB8}\textbf{80.9} & \cellcolor[HTML]{E9F1B1}75.4\\
Solar panel segmentation & IoU & \cellcolor[HTML]{E3F0B3}79.1 & \cellcolor[HTML]{F0EEAF}75.4 & \cellcolor[HTML]{D9EEB6}81.3 & \cellcolor[HTML]{D0EDB8}\textbf{83.4} & \cellcolor[HTML]{D9EFB6}81.2 & \cellcolor[HTML]{D5EEB7}82.1 & \cellcolor[HTML]{DEEFB4}80.2 & \cellcolor[HTML]{D3EDB7}\textbf{82.6} & \cellcolor[HTML]{DFF0B4}79.9 & \cellcolor[HTML]{FADAAA}68.4\\
Underwater object counting & MAE $\downarrow$ & \cellcolor[HTML]{BEE7BB}1.05 & \cellcolor[HTML]{F5B7B0}1.97 & \cellcolor[HTML]{FAD6AA}1.36 & \cellcolor[HTML]{C6E9BA}1.07 & \cellcolor[HTML]{A1DCB7}\textbf{0.98} & \cellcolor[HTML]{F5B7B0}1.60 & \cellcolor[HTML]{F1EDAE}1.22 & \cellcolor[HTML]{F1ECAE}1.22 & \cellcolor[HTML]{91D5B0}\textbf{0.95} & \cellcolor[HTML]{FADEA9}1.30\\
Warehouse footprint & Acc. & \cellcolor[HTML]{D5EEB7}68.7 & \cellcolor[HTML]{F9CAAB}53.1 & \cellcolor[HTML]{EAF1B1}64.7 & \cellcolor[HTML]{E3F0B3}\textbf{66.1} & \cellcolor[HTML]{EDF2B0}64.0 & \cellcolor[HTML]{FADFA9}58.6 & \cellcolor[HTML]{FADFA9}58.4 & \cellcolor[HTML]{F6E5AB}60.3 & \cellcolor[HTML]{D0EDB8}\textbf{69.7} & \cellcolor[HTML]{D9EEB6}67.9\\
Malaria parasite detection & mAP & \cellcolor[HTML]{E4F0B3}49.5 & \cellcolor[HTML]{FADFA9}44.0 & \cellcolor[HTML]{FADCA9}43.4 & \cellcolor[HTML]{EAF1B1}\textbf{48.7} & \cellcolor[HTML]{EEF0AF}47.8 & \cellcolor[HTML]{F5B7B0}35.6 & \cellcolor[HTML]{D0EDB8}\textbf{52.4} & \cellcolor[HTML]{F2ECAE}46.8 & \cellcolor[HTML]{F0EEAE}47.3 & \cellcolor[HTML]{F8C7AC}39.4\\
X-ray casting defect detection & AP & \cellcolor[HTML]{EFEFAF}20.4 & \cellcolor[HTML]{F5B7B0}11.0 & \cellcolor[HTML]{F3E9AD}\textbf{19.9} & \cellcolor[HTML]{F6BAAF}15.8 & \cellcolor[HTML]{F5B7B0}15.3 & \cellcolor[HTML]{F5B7B0}14.6 & \cellcolor[HTML]{91D5B0}\textbf{25.9} & \cellcolor[HTML]{F5B7B0}12.6 & \cellcolor[HTML]{9EDAB5}25.2 & \cellcolor[HTML]{F5B7B0}15.4\\
Parking occupancy detection & AP & \cellcolor[HTML]{D0EDB8}81.1 & \cellcolor[HTML]{F5B7B0}9.18 & \cellcolor[HTML]{F5B7B0}13.3 & \cellcolor[HTML]{F5B7B0}\textbf{36.7} & \cellcolor[HTML]{F5B7B0}24.9 & \cellcolor[HTML]{F5B7B0}8.75 & \cellcolor[HTML]{F5B7B0}16.0 & \cellcolor[HTML]{F5B7B0}31.8 & \cellcolor[HTML]{F5B7B0}\textbf{32.5} & \cellcolor[HTML]{F5B7B0}15.9\\
\midrule
\rowcolor{grouphead}\multicolumn{12}{@{}l@{}}{\sffamily\bfseries\color{reportDeepAccent} Custom Model or Representation Design (CMD)}\\
Knowledge-based VQA & Acc. & \cellcolor[HTML]{9DDAB5}75.2 & \cellcolor[HTML]{BEE6BB}69.9 & \cellcolor[HTML]{96D7B2}76.3 & \cellcolor[HTML]{91D5B0}\textbf{77.1} & \cellcolor[HTML]{9AD9B4}75.6 & \cellcolor[HTML]{96D7B2}76.3 & \cellcolor[HTML]{9FDBB6}74.8 & \cellcolor[HTML]{A2DCB7}74.4 & \cellcolor[HTML]{98D8B3}75.9 & \cellcolor[HTML]{93D6B1}\textbf{76.7}\\
Surgical workflow recognition & Jaccard & \cellcolor[HTML]{A2DCB7}82.8 & \cellcolor[HTML]{BAE5BC}78.4 & \cellcolor[HTML]{98D8B3}84.6 & \cellcolor[HTML]{99D8B3}84.4 & \cellcolor[HTML]{95D7B2}\textbf{85.1} & \cellcolor[HTML]{A2DCB7}82.8 & \cellcolor[HTML]{9CD9B4}83.9 & \cellcolor[HTML]{95D7B2}85.1 & \cellcolor[HTML]{91D5B0}\textbf{85.8} & \cellcolor[HTML]{9DDAB5}83.6\\
Robotic pick damage detection & Acc. & \cellcolor[HTML]{98D8B3}82.1 & \cellcolor[HTML]{CDECB9}72.9 & \cellcolor[HTML]{A2DCB7}80.5 & \cellcolor[HTML]{92D5B0}\textbf{83.2} & \cellcolor[HTML]{9DDAB5}81.4 & \cellcolor[HTML]{ADE0BB}78.6 & \cellcolor[HTML]{97D7B2}82.4 & \cellcolor[HTML]{A6DEB9}79.7 & \cellcolor[HTML]{91D5B0}\textbf{83.4} & \cellcolor[HTML]{93D6B1}83.1\\
Surface anomaly localisation & AUPRO & \cellcolor[HTML]{E9F1B1}71.0 & \cellcolor[HTML]{F4E9AC}67.1 & \cellcolor[HTML]{96D7B2}86.7 & \cellcolor[HTML]{95D7B2}\textbf{86.9} & \cellcolor[HTML]{A9DFBA}83.2 & \cellcolor[HTML]{B8E4BC}80.5 & \cellcolor[HTML]{A3DCB7}84.4 & \cellcolor[HTML]{BDE6BB}79.5 & \cellcolor[HTML]{91D5B0}\textbf{87.6} & \cellcolor[HTML]{9AD9B4}86.0\\
PCB defect detection & mAP & \cellcolor[HTML]{EEF1AF}77.2 & \cellcolor[HTML]{F8C7AC}63.5 & \cellcolor[HTML]{99D8B3}\textbf{95.5} & \cellcolor[HTML]{A5DDB8}93.0 & \cellcolor[HTML]{A8DEB9}92.5 & \cellcolor[HTML]{A2DCB7}93.6 & \cellcolor[HTML]{B3E3BD}90.2 & \cellcolor[HTML]{91D5B0}\textbf{97.1} & \cellcolor[HTML]{9CDAB5}94.8 & \cellcolor[HTML]{B9E5BC}89.1\\
Crop disease classification & Acc. & \cellcolor[HTML]{BCE6BB}72.9 & \cellcolor[HTML]{F5E7AC}60.7 & \cellcolor[HTML]{C9EAB9}70.8 & \cellcolor[HTML]{A2DCB7}\textbf{77.2} & \cellcolor[HTML]{BDE6BB}72.7 & \cellcolor[HTML]{BFE7BB}72.4 & \cellcolor[HTML]{A7DEB9}76.5 & \cellcolor[HTML]{9CDAB5}78.2 & \cellcolor[HTML]{91D5B0}\textbf{80.1} & \cellcolor[HTML]{B1E2BD}74.8\\
Building footprint extraction & F1 & \cellcolor[HTML]{D7EEB6}49.9 & \cellcolor[HTML]{F9D3AA}40.5 & \cellcolor[HTML]{B3E3BD}54.3 & \cellcolor[HTML]{B1E2BD}54.6 & \cellcolor[HTML]{AADFBA}\textbf{55.5} & \cellcolor[HTML]{DCEFB5}49.2 & \cellcolor[HTML]{B1E2BD}54.6 & \cellcolor[HTML]{ADE0BB}55.1 & \cellcolor[HTML]{91D5B0}\textbf{58.5} & \cellcolor[HTML]{C6E9BA}52.0\\
Building damage assessment & xView2 & \cellcolor[HTML]{9FDBB6}69.8 & \cellcolor[HTML]{F5B7B0}22.5 & \cellcolor[HTML]{9EDAB5}\textbf{70.0} & \cellcolor[HTML]{BEE6BB}65.2 & \cellcolor[HTML]{B0E1BC}67.3 & \cellcolor[HTML]{B2E2BD}67.0 & \cellcolor[HTML]{91D5B0}\textbf{71.9} & \cellcolor[HTML]{B7E4BC}66.2 & \cellcolor[HTML]{C0E7BB}64.8 & \cellcolor[HTML]{DCEFB5}60.4\\
Tree-ring delineation & F1 & \cellcolor[HTML]{E3F0B3}72.8 & \cellcolor[HTML]{F6BAAF}53.9 & \cellcolor[HTML]{91D5B0}\textbf{88.3} & \cellcolor[HTML]{C1E8BA}79.4 & \cellcolor[HTML]{B3E3BD}82.1 & \cellcolor[HTML]{DEEFB4}73.8 & \cellcolor[HTML]{AFE1BC}\textbf{82.7} & \cellcolor[HTML]{C1E7BB}79.5 & \cellcolor[HTML]{B5E3BC}81.7 & \cellcolor[HTML]{E7F1B2}72.0\\
Crop type mapping & mIoU & \cellcolor[HTML]{DFF0B4}56.5 & \cellcolor[HTML]{F6E5AB}51.0 & \cellcolor[HTML]{D7EEB6}57.8 & \cellcolor[HTML]{B9E5BC}62.2 & \cellcolor[HTML]{B4E3BD}\textbf{62.9} & \cellcolor[HTML]{EBF2B1}54.6 & \cellcolor[HTML]{C6E9BA}60.3 & \cellcolor[HTML]{CFECB8}59.1 & \cellcolor[HTML]{91D5B0}\textbf{67.8} & \cellcolor[HTML]{C1E8BA}61.0\\
Land-cover change detection & SCS & \cellcolor[HTML]{F8C5AD}15.7 & \cellcolor[HTML]{F5B7B0}10.2 & \cellcolor[HTML]{C0E7BB}22.0 & \cellcolor[HTML]{91D5B0}\textbf{24.4} & \cellcolor[HTML]{B4E3BD}22.6 & \cellcolor[HTML]{FAD6AA}17.1 & \cellcolor[HTML]{BEE6BB}22.1 & \cellcolor[HTML]{CEECB8}21.2 & \cellcolor[HTML]{94D6B1}\textbf{24.2} & \cellcolor[HTML]{D4EEB7}20.9\\
Crop field delineation & PQ & \cellcolor[HTML]{F6BCAF}25.4 & \cellcolor[HTML]{F5B7B0}9.60 & \cellcolor[HTML]{E2F0B3}34.0 & \cellcolor[HTML]{B3E3BD}38.2 & \cellcolor[HTML]{91D5B0}\textbf{41.1} & \cellcolor[HTML]{F5B7B0}23.7 & \cellcolor[HTML]{D6EEB6}35.1 & \cellcolor[HTML]{BCE6BB}37.4 & \cellcolor[HTML]{A0DBB6}\textbf{39.8} & \cellcolor[HTML]{E2F0B3}34.0\\
\midrule
\rowcolor{grouphead}\multicolumn{12}{@{}l@{}}{\sffamily\bfseries\color{reportDeepAccent} Multi-Model Pipeline: Training-Free (MMP-Free)}\\
Livestock re-identification & Score & \cellcolor[HTML]{B7E4BC}89.3 & \cellcolor[HTML]{F9E1A9}71.4 & \cellcolor[HTML]{9EDAB5}94.3 & \cellcolor[HTML]{91D5B0}\textbf{97.0} & \cellcolor[HTML]{93D6B1}96.5 & \cellcolor[HTML]{91D5B0}\textbf{97.0} & \cellcolor[HTML]{94D6B1}96.4 & \cellcolor[HTML]{91D5B0}\textbf{97.0} & \cellcolor[HTML]{94D6B1}96.4 & \cellcolor[HTML]{A7DEB9}92.6\\
Traffic multi-object tracking & IDF1 & \cellcolor[HTML]{BBE5BB}77.9 & \cellcolor[HTML]{F0EEAF}67.1 & \cellcolor[HTML]{ABE0BB}80.7 & \cellcolor[HTML]{91D5B0}\textbf{85.3} & \cellcolor[HTML]{A3DCB7}82.1 & \cellcolor[HTML]{B2E2BD}79.4 & \cellcolor[HTML]{95D7B2}\textbf{84.6} & \cellcolor[HTML]{A4DDB8}81.9 & \cellcolor[HTML]{9EDAB5}83.0 & \cellcolor[HTML]{BAE5BC}78.0\\
Safety compliance detection & AP & \cellcolor[HTML]{D8EEB6}73.8 & \cellcolor[HTML]{F7E4AA}64.9 & \cellcolor[HTML]{BCE6BB}79.1 & \cellcolor[HTML]{DEEFB4}72.6 & \cellcolor[HTML]{91D5B0}\textbf{86.9} & \cellcolor[HTML]{A5DDB8}83.2 & \cellcolor[HTML]{AADFBA}82.3 & \cellcolor[HTML]{A8DEB9}82.8 & \cellcolor[HTML]{9BD9B4}\textbf{85.1} & \cellcolor[HTML]{B2E2BD}81.0\\
Aerial building damage mapping & xView2 & \cellcolor[HTML]{A9DFBA}56.1 & \cellcolor[HTML]{F5B7B0}27.0 & \cellcolor[HTML]{C9EAB9}52.1 & \cellcolor[HTML]{A9DFBA}56.1 & \cellcolor[HTML]{9EDAB5}\textbf{57.4} & \cellcolor[HTML]{C4E9BA}52.7 & \cellcolor[HTML]{C3E8BA}52.8 & \cellcolor[HTML]{B2E2BD}55.0 & \cellcolor[HTML]{91D5B0}\textbf{59.0} & \cellcolor[HTML]{D0EDB8}51.3\\
6D object pose estimation & AR & \cellcolor[HTML]{F5B7B0}27.6 & \cellcolor[HTML]{F5B7B0}1.00 & \cellcolor[HTML]{96D7B2}81.3 & \cellcolor[HTML]{95D6B1}\textbf{81.6} & \cellcolor[HTML]{A4DDB8}79.0 & \cellcolor[HTML]{F5B7B0}30.8 & \cellcolor[HTML]{96D7B2}81.3 & \cellcolor[HTML]{A3DCB7}79.1 & \cellcolor[HTML]{91D5B0}\textbf{82.2} & \cellcolor[HTML]{CAEBB9}72.4\\
Sign language recognition & Acc. & \cellcolor[HTML]{E6F1B2}70.6 & \cellcolor[HTML]{F8C6AC}56.3 & \cellcolor[HTML]{B8E5BC}79.4 & \cellcolor[HTML]{C1E8BA}77.8 & \cellcolor[HTML]{91D5B0}\textbf{86.5} & \cellcolor[HTML]{D3EDB7}74.6 & \cellcolor[HTML]{DBEFB5}73.0 & \cellcolor[HTML]{B0E1BC}\textbf{81.0} & \cellcolor[HTML]{B0E1BC}\textbf{81.0} & \cellcolor[HTML]{D7EEB6}73.8\\
Waste material quantification & WAPE $\downarrow$ & \cellcolor[HTML]{F9C9AC}66.3 & \cellcolor[HTML]{F5B7B0}78.9 & \cellcolor[HTML]{DDEFB5}52.1 & \cellcolor[HTML]{C7E9BA}49.2 & \cellcolor[HTML]{AADFBA}\textbf{46.1} & \cellcolor[HTML]{F9D2AA}63.4 & \cellcolor[HTML]{93D6B1}43.9 & \cellcolor[HTML]{B1E2BD}46.8 & \cellcolor[HTML]{91D5B0}\textbf{43.7} & \cellcolor[HTML]{F8C6AC}67.3\\
\midrule
\rowcolor{grouphead}\multicolumn{12}{@{}l@{}}{\sffamily\bfseries\color{reportDeepAccent} Multi-Model Pipeline: Trained (MMP-Train)}\\
Chest X-ray screening & LROC & \cellcolor[HTML]{C1E8BA}77.3 & \cellcolor[HTML]{E8F1B1}69.7 & \cellcolor[HTML]{9AD9B4}84.3 & \cellcolor[HTML]{A5DDB8}82.4 & \cellcolor[HTML]{91D5B0}\textbf{85.9} & \cellcolor[HTML]{C8EAB9}76.0 & \cellcolor[HTML]{B6E4BC}79.2 & \cellcolor[HTML]{ABDFBA}81.3 & \cellcolor[HTML]{97D7B2}\textbf{84.8} & \cellcolor[HTML]{C6E9BA}76.5\\
Camera-trap species classification & Macro-F1 & \cellcolor[HTML]{EBF2B0}56.1 & \cellcolor[HTML]{FAD8AA}49.4 & \cellcolor[HTML]{A1DBB6}67.5 & \cellcolor[HTML]{95D7B2}69.2 & \cellcolor[HTML]{94D6B1}\textbf{69.3} & \cellcolor[HTML]{DAEFB5}59.0 & \cellcolor[HTML]{D1EDB8}60.5 & \cellcolor[HTML]{91D5B0}\textbf{69.8} & \cellcolor[HTML]{AADFBA}66.1 & \cellcolor[HTML]{B8E4BC}64.1\\
Container code recognition & F1 & \cellcolor[HTML]{DCEFB5}75.8 & \cellcolor[HTML]{FAE0A9}66.1 & \cellcolor[HTML]{91D5B0}\textbf{90.2} & \cellcolor[HTML]{91D5B0}\textbf{90.2} & \cellcolor[HTML]{DFF0B4}75.1 & \cellcolor[HTML]{E4F0B2}74.0 & \cellcolor[HTML]{99D8B3}\textbf{88.7} & \cellcolor[HTML]{AEE1BC}84.7 & \cellcolor[HTML]{A8DEB9}85.9 & \cellcolor[HTML]{C6E9BA}80.3\\
Power-line insulator inspection & Score & \cellcolor[HTML]{C8EAB9}79.3 & \cellcolor[HTML]{F9D2AA}61.6 & \cellcolor[HTML]{F0EEAF}70.5 & \cellcolor[HTML]{91D5B0}\textbf{89.6} & \cellcolor[HTML]{B3E3BD}83.2 & \cellcolor[HTML]{E4F0B3}73.6 & \cellcolor[HTML]{DBEFB5}75.5 & \cellcolor[HTML]{E0F0B4}74.5 & \cellcolor[HTML]{9DDAB5}\textbf{87.4} & \cellcolor[HTML]{F1EDAE}69.9\\
Pill identification & Acc. & \cellcolor[HTML]{F0EEAE}65.1 & \cellcolor[HTML]{F7C3AD}53.1 & \cellcolor[HTML]{CAEBB9}73.2 & \cellcolor[HTML]{91D5B0}\textbf{83.1} & \cellcolor[HTML]{9BD9B4}81.4 & \cellcolor[HTML]{D0EDB8}72.2 & \cellcolor[HTML]{F5E7AC}63.0 & \cellcolor[HTML]{FAE1A9}61.1 & \cellcolor[HTML]{9FDBB6}\textbf{80.7} & \cellcolor[HTML]{F7E4AB}62.2\\
Surgical instrument audit & Score & \cellcolor[HTML]{D0EDB8}97.7 & \cellcolor[HTML]{F5B7B0}52.2 & \cellcolor[HTML]{D5EEB7}96.2 & \cellcolor[HTML]{D0EDB8}\textbf{97.7} & \cellcolor[HTML]{D0EDB8}\textbf{97.7} & \cellcolor[HTML]{EBF2B0}90.3 & \cellcolor[HTML]{E6F1B2}91.7 & \cellcolor[HTML]{D5EEB7}96.2 & \cellcolor[HTML]{D0EDB8}\textbf{97.7} & \cellcolor[HTML]{DAEFB6}95.1\\
Packaging line inspection & F1 & \cellcolor[HTML]{E1F0B3}91.6 & \cellcolor[HTML]{F6BEAE}68.8 & \cellcolor[HTML]{EFEFAF}87.3 & \cellcolor[HTML]{D0EDB8}\textbf{96.2} & \cellcolor[HTML]{E0F0B4}91.9 & \cellcolor[HTML]{EEF0AF}87.7 & \cellcolor[HTML]{F6E6AB}83.6 & \cellcolor[HTML]{D8EEB6}\textbf{94.1} & \cellcolor[HTML]{DAEFB5}93.4 & \cellcolor[HTML]{E1F0B3}91.6\\
Pothole detection and tracking & HOTA & \cellcolor[HTML]{E0F0B4}48.8 & \cellcolor[HTML]{F9D1AA}40.3 & \cellcolor[HTML]{E2F0B3}48.5 & \cellcolor[HTML]{D9EEB6}49.8 & \cellcolor[HTML]{D2EDB8}\textbf{50.8} & \cellcolor[HTML]{FAE0A9}43.1 & \cellcolor[HTML]{F7E5AB}44.1 & \cellcolor[HTML]{E4F0B3}48.3 & \cellcolor[HTML]{D0EDB8}\textbf{51.1} & \cellcolor[HTML]{F0EEAE}46.1\\
Sports tracking \& event spotting & Score & \cellcolor[HTML]{DAEFB5}79.9 & \cellcolor[HTML]{F9D1AA}64.9 & \cellcolor[HTML]{F4E9AC}72.5 & \cellcolor[HTML]{D0EDB8}\textbf{82.3} & \cellcolor[HTML]{DCEFB5}79.5 & \cellcolor[HTML]{FADFA9}69.1 & \cellcolor[HTML]{EFEFAF}74.7 & \cellcolor[HTML]{D8EEB6}\textbf{80.4} & \cellcolor[HTML]{E3F0B3}78.0 & \cellcolor[HTML]{F2EBAD}73.1\\
Skin lesion classification & Acc. & \cellcolor[HTML]{D0EDB8}73.6 & \cellcolor[HTML]{F0EEAE}66.5 & \cellcolor[HTML]{EFEFAF}66.9 & \cellcolor[HTML]{E5F1B2}\textbf{69.3} & \cellcolor[HTML]{F1ECAE}65.9 & \cellcolor[HTML]{F3E9AD}65.0 & \cellcolor[HTML]{E7F1B2}68.9 & \cellcolor[HTML]{EDF2B0}67.8 & \cellcolor[HTML]{D9EEB6}\textbf{71.8} & \cellcolor[HTML]{EFEFAF}66.8\\
Parking space availability & F1 & \cellcolor[HTML]{DEEFB4}91.5 & \cellcolor[HTML]{F6BCAF}67.5 & \cellcolor[HTML]{F5B7B0}52.9 & \cellcolor[HTML]{E9F1B1}88.7 & \cellcolor[HTML]{D3EDB7}\textbf{94.3} & \cellcolor[HTML]{F6E6AB}82.8 & \cellcolor[HTML]{F5B7B0}58.9 & \cellcolor[HTML]{E9F1B1}88.7 & \cellcolor[HTML]{D0EDB8}\textbf{95.2} & \cellcolor[HTML]{F9E2AA}81.1\\
Vehicle flow counting & Score & \cellcolor[HTML]{D0EDB8}82.1 & \cellcolor[HTML]{F9CFAB}64.1 & \cellcolor[HTML]{F6E6AB}71.4 & \cellcolor[HTML]{E8F1B1}\textbf{76.7} & \cellcolor[HTML]{F6E6AB}71.3 & \cellcolor[HTML]{F7C0AE}59.4 & \cellcolor[HTML]{F3E9AD}72.4 & \cellcolor[HTML]{DBEFB5}\textbf{79.6} & \cellcolor[HTML]{EFF0AF}74.7 & \cellcolor[HTML]{F9D3AA}65.2\\
\midrule
\multicolumn{2}{@{}l}{\sffamily\bfseries Mean} & 67.4 & 50.7 & 68.5 & \textbf{72.1} & 71.2 & 64.0 & 68.5 & 70.2 & \textbf{72.8} & 66.5\\
\bottomrule\end{tabular*}
\caption{\textbf{Performance of frontier models on \project across modeling approaches.} We evaluate four frontier models (GPT-6 Astra, Claude Fable 5.2, Gemini 4 Neon, and Muse Wonder Full) in the \cvagent and \cvexpert settings across all 46 problems, alongside human expert references and the standalone coding-agent baseline. Bold denotes the best model in each setting, \emph{Score} denotes a task-specific composite metric, and \emph{Mean} reports the unified 0--100 score ($s_{100}$). Cell shading provides a visual cue from lower to higher per-task performance ({\setlength{\fboxsep}{0pt}Lowest\enspace \colorbox[HTML]{F5B7B0}{\rule{0pt}{5pt}\rule{5pt}{0pt}}\colorbox[HTML]{F9CBAB}{\rule{0pt}{5pt}\rule{5pt}{0pt}}\colorbox[HTML]{FAE0A9}{\rule{0pt}{5pt}\rule{5pt}{0pt}}\colorbox[HTML]{EDF2B0}{\rule{0pt}{5pt}\rule{5pt}{0pt}}\colorbox[HTML]{D1EDB8}{\rule{0pt}{5pt}\rule{5pt}{0pt}}\colorbox[HTML]{B1E2BD}{\rule{0pt}{5pt}\rule{5pt}{0pt}}\colorbox[HTML]{91D5B0}{\rule{0pt}{5pt}\rule{5pt}{0pt}}\enspace Highest}; inverted for $\downarrow$).}
\label{tab:results}
\end{table}

%% file: sections/06_analysis.tex
\section{Analysis}
\label{sec:analysis}

To explain the results in \cref{sec:results}, we analyze performance across four dimensions: modeling approaches
(\cref{sec:approaches}), CV challenges (\cref{sec:challenges}), methodological decisions (\cref{sec:decisions}), and
agentic capabilities (\cref{sec:trajectories}).

\subsection{How Does the Required Modeling Approach Affect Performance?}
\label{sec:approaches}

\begin{figure}[t]
  \centering
  \includegraphics[width=\linewidth]{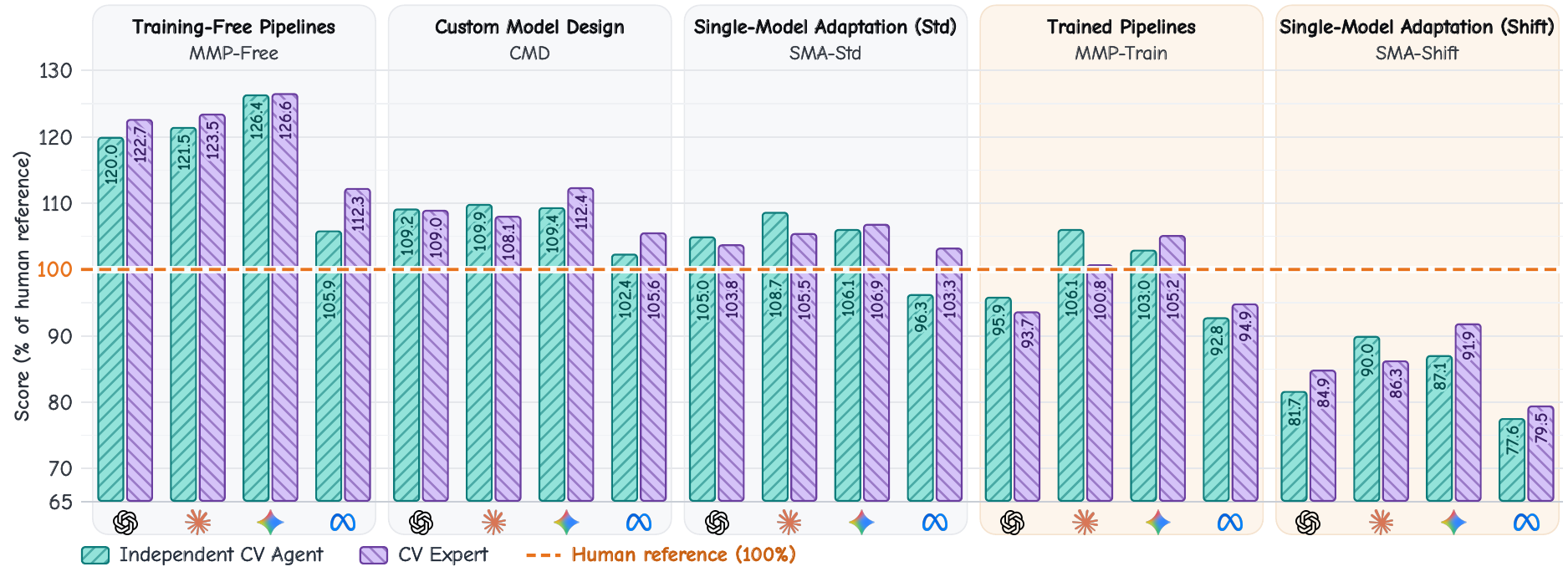}
  \caption{\textbf{Performance across modeling approaches in both evaluation settings.}
  Group mean scores as a percentage of the human expert reference (dashed line), ordered left to right from easiest to
  hardest across the five modeling approaches.
  Model logos follow \cref{tab:results}.}
  \label{fig:approaches}
\end{figure}

\boldpara{Difficulty across modeling approaches.} \project organizes problems into \emph{five} modeling approaches
(\cref{sec:modeling}): \textbf{i)}~single-model adaptation with faithful validation (SMA-Std),
\textbf{ii)}~single-model adaptation under hidden distribution shift (SMA-Shift), \textbf{iii)}~custom model or
representation design (CMD), \textbf{iv)}~training-free multi-model pipelines (MMP-Free), and \textbf{v)}~trained
multi-model pipelines (MMP-Train).
To enable cross-task comparison across groups with different metrics, \cref{fig:approaches}
reports each group's mean unified score as a percentage of the human reference. The results reveal a consistent
difficulty ranking across both \cvagent and \cvexpert: in \cvexpert, models perform well on MMP-Free (121.3\%),
CMD (108.8\%), and SMA-Std (104.9\%), whereas performance drops below the human reference on MMP-Train (98.7\%) and
falls sharply on SMA-Shift (85.7\%).

Notably, CMD is not a primary bottleneck: frontier models consistently build effective task-specific solutions around
pretrained models by adapting input--output representations, objectives, and decoding to capture cross-input
relationships and structural targets. Instead, difficulty concentrates in two approaches with distinct failure modes.
\textbf{i)}~\emph{SMA-Shift} suffers from validation blindness, as models tune on in-distribution validation splits
that do not reflect test-time shifts in camera, sensor, or imaging conditions.
In \cvexpert, no model reaches the human reference, though Neon narrows the gap most (91.9\% of the human reference vs.\ 79.5--86.3\% for others),
using rigorous cross-validation strategies to test generalization beyond the standard split.
\textbf{ii)}~\emph{MMP-Train} proves substantially more challenging than SMA-Std or MMP-Free. Although frontier
models decompose problems effectively and chain frozen specialist models well, training linked stages together
introduces compounding difficulties. Adapting an upstream model alters the intermediate predictions passed to
downstream components, making joint tuning harder and allowing early errors to propagate to the final output.

\boldpara{Impact of delegation across approaches.} Comparing \cvagent and \cvexpert in \cref{fig:approaches} shows that
delegation depends on how tightly modeling decisions couple with training.
\textbf{i)}~\emph{MMP-Free and CMD:} Delegation largely preserves or improves accuracy, as pipelines composing frozen
specialists and custom formulations can be specified clearly by the planner via high-level instructions.
\textbf{ii)}~\emph{SMA-Std and MMP-Train:} Astra and Fable decline across both training-centric approaches (with Fable
dropping sharply on MMP-Train), whereas Neon and Muse improve across both; for strong end-to-end coders, iterative
fine-tuning and multi-stage training benefit from direct inspection of training progress and error propagation.
\textbf{iii)}~\emph{SMA-Shift:} Neon, Astra, and Muse all improve under delegation, while only Fable declines. Overall,
both Neon and Muse improve across all five approaches, with Neon achieving the highest \cvexpert score in every
approach (\cref{sec:overall}).

\begin{reporttakeaway}[Takeaway]
Training-free pipelines, custom model design, and single-model adaptation with faithful validation are handled reliably
in both settings, whereas trained pipelines and hidden distribution shift remain primary bottlenecks; under delegation,
Neon and Muse improve across all five approaches, with Neon leading every approach.
\end{reporttakeaway}

\subsection{Which Practical CV Challenges Can Frontier Models Overcome?}
\label{sec:challenges}

\begin{figure}[t]
  \centering
  \includegraphics[width=\linewidth]{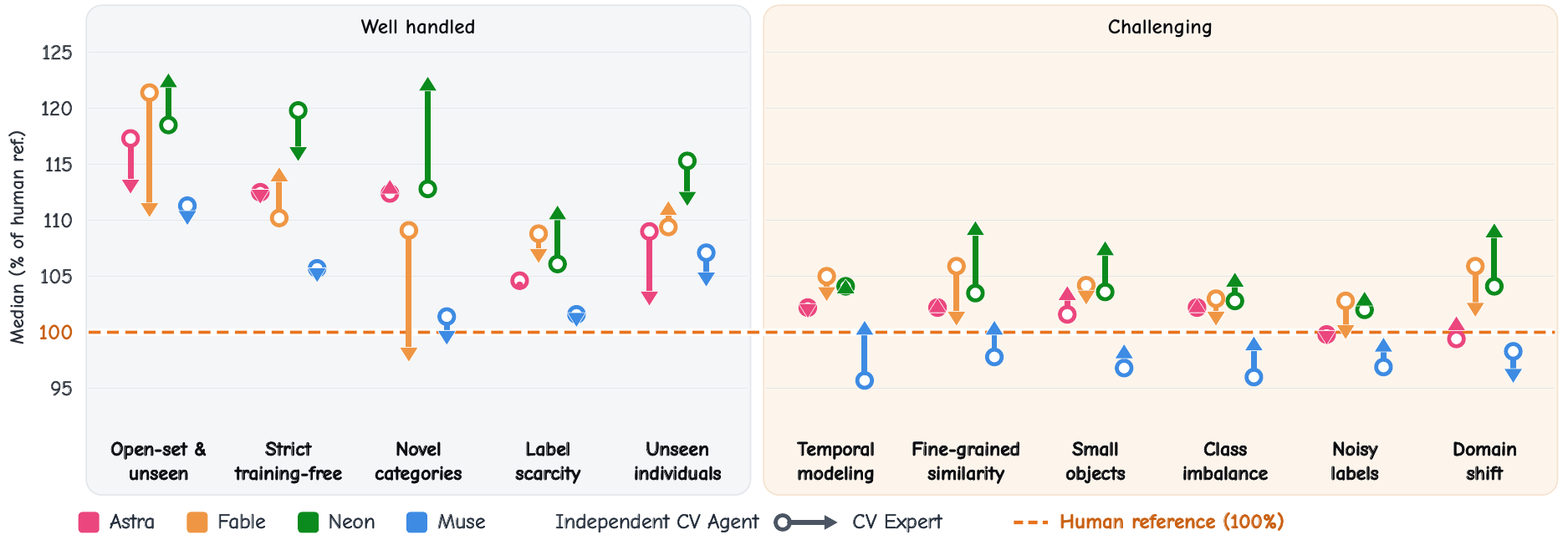}
  \caption{\textbf{Performance across practical CV challenges in both evaluation settings.} Median per-task score
  relative to the human expert reference (dashed line), showing the shift from \cvagent (circle) to \cvexpert
  (arrowhead) across well-handled challenges (left) and persistent bottlenecks (right).}
  \label{fig:challenges}
\end{figure}

\project spans a broad set of real-world computer vision challenges across perception, supervision, and distribution
shift (\cref{sec:coverage,fig:coverage}), enabling a systematic diagnosis of which practical difficulties frontier
models handle effectively and which remain challenging. \Cref{fig:challenges} compares median per-task scores relative to
the human reference and shows each model's shift from \cvagent to \cvexpert, revealing that challenges separate into two groups.
\textbf{i)}~\emph{Well-handled generalization challenges:} Open-set and unseen anomalies, strict training-free
constraints, novel categories, scarce labels, and unseen individuals are handled consistently well. Rather than training
from scratch, models assemble pretrained foundation and specialist models (e.g., DINOv2~\citep{oquab2023dinov2}, CLIP~\citep{radford2021learning}, SigLIP~\citep{zhai2023sigmoid}, SAM~\citep{kirillov2023segment}) into
frozen-feature, retrieval, or zero-shot pipelines that generalize directly.
\textbf{ii)}~\emph{Persistent practical bottlenecks:} In contrast, noisy labels, domain shifts, class imbalance,
fine-grained similarity, small low-contrast objects, and temporal modeling remain substantially harder, where label
noise and domain shift cause the largest drops across models.

Two factors explain why these bottlenecks persist. \emph{First,} although 85\% of problems evaluate under distribution
shift (\cref{sec:coverage}), explicit domain or test-time adaptation appears in only roughly 13\% of runs; most default
to standard supervised fine-tuning, which struggles with noisy labels, small low-contrast objects, and imaging shifts.
\emph{Second,} \emph{performance degrades progressively as challenges compound within a task}, dropping sharpest on
heavily compounded problems (e.g., tasks combining nine simultaneous challenges). Under delegation from \cvagent to
\cvexpert, \cref{fig:challenges} also shows clear differences in model robustness: Neon improves on all six challenging
categories and remains the only model exceeding the human reference under noisy labels, whereas Fable drops on all six.

\begin{reporttakeaway}[Takeaway]
Frontier models handle generalization challenges well (open-set detection, novel categories, scarce labels, unseen
individuals, training-free), whereas noisy labels, domain shifts, class imbalance, fine-grained similarity, small
low-contrast objects, and temporal modeling remain persistent bottlenecks. Performance degrades sharply when multiple
challenges compound within a single task.
\end{reporttakeaway}

\subsection{What Methodological Decisions Distinguish Successful Solutions?}
\label{sec:decisions}

\boldpara{Beyond specialist model selection.} \emph{Hard Vision, Easy Vision}~\citep{rasheed2026hard} showed that
frontier models applied directly perform strongly on semantic understanding yet trail dedicated specialists on
precision-demanding tasks. In \project, we instead examine whether they can build deployable solutions by leveraging
existing advances in the field. Our analysis shows that frontier models reliably identify appropriate specialist models and
compose coherent pipelines, so model family selection is not the primary bottleneck: 75\% of lower-performing runs
already choose a suitable specialist family.

Instead, stronger and weaker solutions on the same problem separate on \textbf{four methodological decisions}.
\textbf{i)}~\emph{Problem reformulation:} effective solutions adapt input representation, prediction targets, and output
decoding to the task structure and metric rather than an off-the-shelf formulation (e.g., template comparison for defect
detection).
\textbf{ii)}~\emph{Task-appropriate visual representations:} even within suitable model families, stronger solutions
identify and extract the type and granularity of representation that captures the cues the task depends on (e.g., local vs.\ global,
pixel- vs.\ box-level, or temporal vs.\ single-frame features).
\textbf{iii)}~\emph{Spatial decomposition:} models must judge when to focus on local foreground regions and when to
preserve surrounding context (e.g., cropping or tiling for small dense targets, preserving background when scene cues
matter).
\textbf{iv)}~\emph{Preserving critical visual information:} strong solutions retain essential image properties including
native resolution, physical scale, and imaging invariants (e.g., avoiding excessive downsampling or unsuitable
augmentations).
Along these axes, Neon most consistently selects task-appropriate representations, Fable excels at preserving critical
visual information, Astra stands out for problem reformulation, and Muse more often loses visual detail
despite choosing standard backbones.

\boldpara{Distinct model problem-solving strategies.} Because \cvexpert delegates coding to a fixed implementer, its
trajectories directly show how each model plans and directs development, revealing four distinct CV engineering
strategies across architectural exploration, validation, and compute allocation (\cref{tab:cost}):
\begin{itemize}[itemsep=1.5pt,topsep=1.5pt]
  \item \textbf{Neon} (\emph{Kaggle Grandmaster}): Neon pursues broad empirical optimization by combining architectural
  diversity, validation discipline, and inference-time refinement. It audits data upfront, adds new model families in
  78\% of runs, and combines cross-family ensembling, grouped cross-validation, and test-time augmentation for
  the highest \cvexpert accuracy and shift robustness.
  \item \textbf{Astra} (\emph{Single-Model Minimalist}): Astra focuses on iteratively refining a single formulation
  rather than exploring ensembles. Although it runs the most planning rounds (\cref{tab:cost}), it stays within its
  initial model families in 53\% of runs and rarely uses ensembling or cross-validation, which helps on CMD but hurts
  robustness under SMA-Shift.
  \item \textbf{Fable} (\emph{Fast Pragmatist}): Fable prioritizes fast, reliable execution with established
  architectures (e.g., YOLO~\citep{redmon2016you}, ConvNeXt~\citep{liu2022convnet}), moving directly to a round-1 baseline, staying within initial model families in
  66\% of runs, and finishing earliest in the fewest rounds. This makes it the strongest \cvagent and drives the
  largest \cvexpert cost reduction, but stopping after only a few rounds limits its \cvexpert gains on problems
  requiring deeper iterative refinement.
  \item \textbf{Muse} (\emph{Budget-Conscious Standardizer}): Muse applies conventional pretrained backbones and default
  recipes at the lowest cost. It performs competitively on SMA-Std and CMD, where standard fine-tuning or custom heads
  are sufficient, but falls behind on MMP-Train and SMA-Shift, which require broader exploration, stronger validation,
  and careful multi-stage tuning.
\end{itemize}

\begin{reporttakeaway}[Takeaway]
Model family selection is not the primary bottleneck; stronger and weaker solutions instead separate on problem
reformulation, visual representation, spatial decomposition, and preserving critical visual information. Frontier models
also follow distinct CV engineering strategies that shape their trade-offs across exploration, validation rigor, and
cost.
\end{reporttakeaway}

\subsection{How Do Agentic Capabilities Influence Solution Development?}
\label{sec:trajectories}

\begin{figure}[t]
  \centering
  \includegraphics[width=\linewidth]{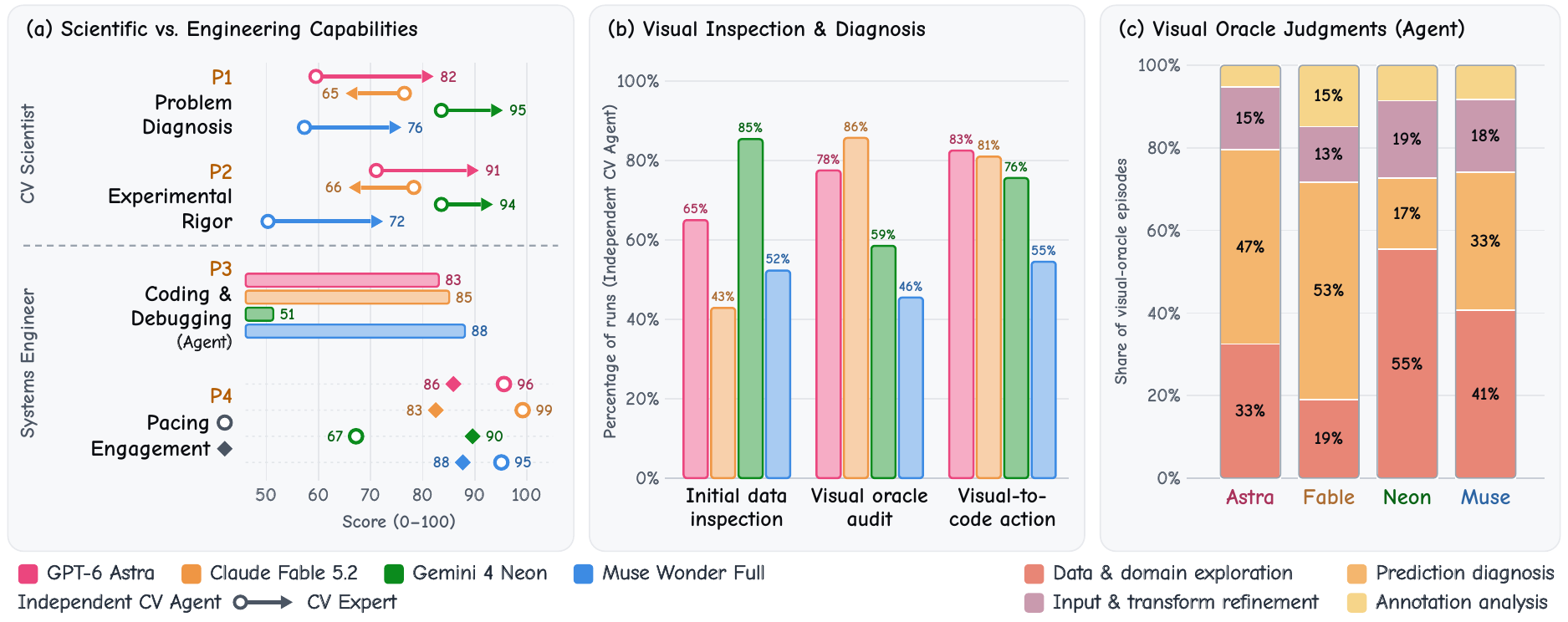}
  \caption{\textbf{Agentic capabilities and visual inspection behavior.}
  \textbf{(a)}~Scientific vs.\ engineering capability scores (0--100) grouped into \emph{CV Scientist} (problem
  diagnosis and experimental rigor) and \emph{Systems Engineer} (coding and debugging in \cvagent; pacing in \cvagent
  and engagement in \cvexpert).
  \textbf{(b)}~Share of \cvagent runs performing initial data inspection, visual oracle auditing, and visual-to-code
  actions.
  \textbf{(c)}~Distribution of visual-inspection episodes across four roles in \cvagent.}
  \label{fig:pillars}
\end{figure}

To understand how frontier models behave as autonomous computer vision agents and what strengths enable them to solve
end-to-end vision problems, we examine their execution traces along three dimensions (\cref{fig:pillars}):
\textbf{i)}~evaluating the scientific and engineering capabilities exhibited during solution development,
\textbf{ii)}~examining whether and how models apply their direct visual perception while building solutions, and
\textbf{iii)}~identifying how models use direct visual inspection across development and how effectively those
observations guide improvements.

\boldpara{Scientific reasoning versus systems engineering.} To separate high-level CV reasoning from hands-on execution,
we evaluate agent traces across four capabilities grouped into two behaviors (\cref{fig:pillars}(a)). \emph{Scientific
behavior} covers \textbf{i)}~\emph{problem diagnosis} (data inspection, error analysis, and bottleneck identification)
and \textbf{ii)}~\emph{experimental rigor} (fair evaluation design, systematic testing, and evidence-driven iteration),
whereas \emph{engineering behavior} covers \textbf{iii)}~\emph{coding and debugging} (code reliability, error recovery,
and avoiding debugging loops) and \textbf{iv)}~\emph{pacing} in \cvagent (managing the time budget to finish on time)
and \emph{engagement} in \cvexpert (persisting across rounds rather than stopping early).
Separating these two behaviors explains why model rankings reverse between \cvagent and \cvexpert. In \cvagent, Fable
is the most balanced model across both scientific and engineering capabilities. Neon already leads in scientific
reasoning, yet weaker coding resilience and budget pacing constrain its standalone performance (\cref{tab:cost}), similar to execution bottlenecks observed in long-horizon ML agents~\citep{wijk2024re}.
Delegating implementation in \cvexpert removes this execution bottleneck and lifts diagnosis and experimental rigor for
Neon, Astra, and Muse, whereas Fable declines on both capabilities due to shorter planning rounds and fewer refinement
iterations.

\boldpara{Vision helps improve vision.} Prior work shows strong direct visual recognition in frontier
models~\citep{rasheed2026hard}, raising whether autonomous vision agents rely purely on code and literature knowledge
or actively apply direct perception during development. Our traces show that vision helps improve vision: even where
frontier models struggle to output dense, pixel-accurate predictions directly, they deploy their own perception as a
qualitative visual oracle across three behaviors in \cvagent (\cref{fig:pillars}(b)): \textbf{i)}~\emph{initial data
inspection}, examining raw samples before building a first baseline; \textbf{ii)}~\emph{visual oracle auditing},
inspecting rendered predictions, visual transforms, or error overlays mid-run to judge quality beyond scalar metrics;
and \textbf{iii)}~\emph{visual-to-code actions}, translating visual observations into modeling ideas, diagnostic
scripts, or pipeline changes. Models differ clearly in when they apply direct vision. Neon performs thorough initial
data inspection before building its first baseline, then relies primarily on code-based error analysis mid-run,
invoking visual overlays selectively when a baseline struggles. In contrast, Fable and Astra perform initial data
inspection less often, yet rely heavily on iterative visual oracle auditing and consistently turn visual findings into
code and pipeline actions.

\boldpara{How agents use direct vision across development.} Across \cvagent traces, frontier models use direct
perception in four distinct ways (\cref{fig:pillars}(c)):
\begin{itemize}[itemsep=1.5pt,topsep=2pt]
  \item \textbf{Data and domain exploration:} During modeling, agents inspect raw images, video frames, and train--test
  comparisons to understand object scale, scene layout, and visual domain shifts (such as lighting, stain, resolution,
  or background differences), grounding their design choices directly in the data.
  \item \textbf{Prediction diagnosis:} In their core visual-oracle role, agents overlay intermediate predictions onto
  images or video frames, such as error grids, worst-failure examples, mask overlays, and tracking trajectories, to see
  \emph{why} a model failed (missed small or occluded targets, merged boxes, localization errors, or background
  distractors).
  On zero-shot and cross-domain tasks, agents also inspect rendered predictions on unlabeled test scenes where no ground
  truth exists, relying on direct vision as the sole judge of output quality.
  \item \textbf{Input and transform refinement:} When engineering task-specific preprocessing, agents inspect
  intermediate inputs and custom transforms, including crops and regions of interest, geometric alignments or warps,
  stain or background-difference transforms, and rendered templates, to judge whether the transformed inputs make
  visual sense and preserve critical detail without clipping, misalignment, or artifacts that scalar metrics cannot
  expose.
  \item \textbf{Annotation analysis:} Agents examine ground-truth overlays and apparent false positives directly against
  the image pixels to understand what the task's supervision actually expects, including labeling conventions,
  annotation scope (which regions or object parts are labeled), and real-world missing objects or label
  inconsistencies, helping them align training and post-processing with the data rather than chasing spurious errors.
\end{itemize}
Models develop distinct visual habits across these roles (\cref{fig:pillars}(c)): Neon uses vision primarily for data
and domain exploration and input and transform refinement, whereas Fable and Astra lean heavily on iterative prediction
diagnosis, with Fable engaging most broadly across annotation analysis as well. Across models, these visual
observations carry directly into the final solutions through concrete refinements.

\begin{reporttakeaway}[Takeaway]
\emph{Vision helps improve vision:} during autonomous development, frontier models deploy direct perception as a visual
oracle to explore data and domain shifts, diagnose predictions, refine visual transforms, and analyze annotations,
turning visual observations into stronger pipelines.
\end{reporttakeaway}

%% file: sections/07_conclusion.tex
\section{Conclusion}
\label{sec:conclusion}
AutoCV-Bench explores a shift from using frontier models as visual predictors to using them as autonomous computer vision engineers. 
Across 46 practical problems, frontier models achieve performance comparable to human expert references on average, while revealing limitations in problem formulation, adaptation, and multi-stage pipeline design. 
Our findings suggest that a promising role for frontier models is not to replace specialized vision models, but to autonomously develop and improve them through visual reasoning and experimentation. 
This opens new directions for building more capable, efficient, and reliable AI research agents.